\documentclass{article}

\usepackage[preprint]{icwm}
\makeatletter\renewcommand{\@noticestring}{Submitted to \@icwmordinal\/ International Conference on World Modeling (ICWM \@icwmyear).}\makeatother

\usepackage[utf8]{inputenc}
\usepackage[T1]{fontenc}
\usepackage{hyperref}
\usepackage{url}
\usepackage{booktabs}
\usepackage{amsfonts}
\usepackage{amsmath}
\usepackage{amssymb}
\usepackage{amsthm}
\usepackage{microtype}
\usepackage[table]{xcolor}
\definecolor{icrow}{RGB}{226,236,250}
\usepackage{graphicx}
\usepackage{tikz}
\usetikzlibrary{arrows.meta,positioning}

\theoremstyle{definition}
\newtheorem{proposition}{Proposition}

\newcommand{\na}[1]{\textcolor{red}{n/a}}

\title{Prediction Error Is Not Change:\\What Teaches a World Model to Notice That the World Changed}

\author{%
  Shubh Garg$^{1}$ \quad Divyansh Pandey$^{2}$ \quad Kapil Wanaskar$^{3}$ \quad Aman Chadha$^{4}$\thanks{Work done outside role at Google.} \\
  \textbf{Vinija Jain$^{4\ast}$ \quad Gaytri Jena$^{5}$ \quad Amit Sheth$^{1}$} \\[3pt]
  $^{1}$Indian AI Research Organisation (IAIRO), India \quad $^{2}$Independent Researcher \quad $^{3}$Canva, USA \\
  $^{4}$Google, USA \quad $^{5}$University of California, Berkeley, USA
}

\begin{document}

\maketitle

\begin{abstract}
World models are often read through their surprise: an observation they failed to predict is taken as news about the world. A robot returning to a room needs exactly this news, but a moved object and a change of daylight, dust or exposure surprise a world model alike. Prediction error says that something is different, not that the \emph{world} changed. We show that, even in a linear-Gaussian model, training to predict cannot guarantee telling the two apart. In our tests, a large video world model (V-JEPA~2) finds a lighting change more surprising than a moved object once the camera has turned. What separates them is paired supervision, and a robot collects it for free. Each time it opens a drawer or moves an object, its own before/after views show what changed and where. \emph{Interaction contrast} (IC) adds one term to an action-conditioned patch JEPA. It pushes apart the patches the robot changed and pulls together those it did not, without manual annotations. In held-out simulated houses, IC raises the AUC for ``did anything change while I was away?'' from 0.54 to 0.77 and beats all seven world-model baselines. On a balanced test where the new view alone carries no answer, only models that combine these pairs with an action-conditioned world model rise above chance (IC 0.64, a supervised loss on the same pairs 0.64). Choosing where to look again by IC's residual makes a robot's memory more accurate, closing 40\% of the gap between random choice and an oracle. The gain carries over to an unseen simulator under darkness and dust ($+0.28$ AUC over DINOv3), to real kitchen videos ($+0.17$) and to training on 3,753 real robot episodes ($+0.09$). A world model's surprise is only as meaningful as the pairs it was trained to separate.
\end{abstract}

\begin{figure}[!ht]
\centering
\includegraphics[width=0.8\linewidth]{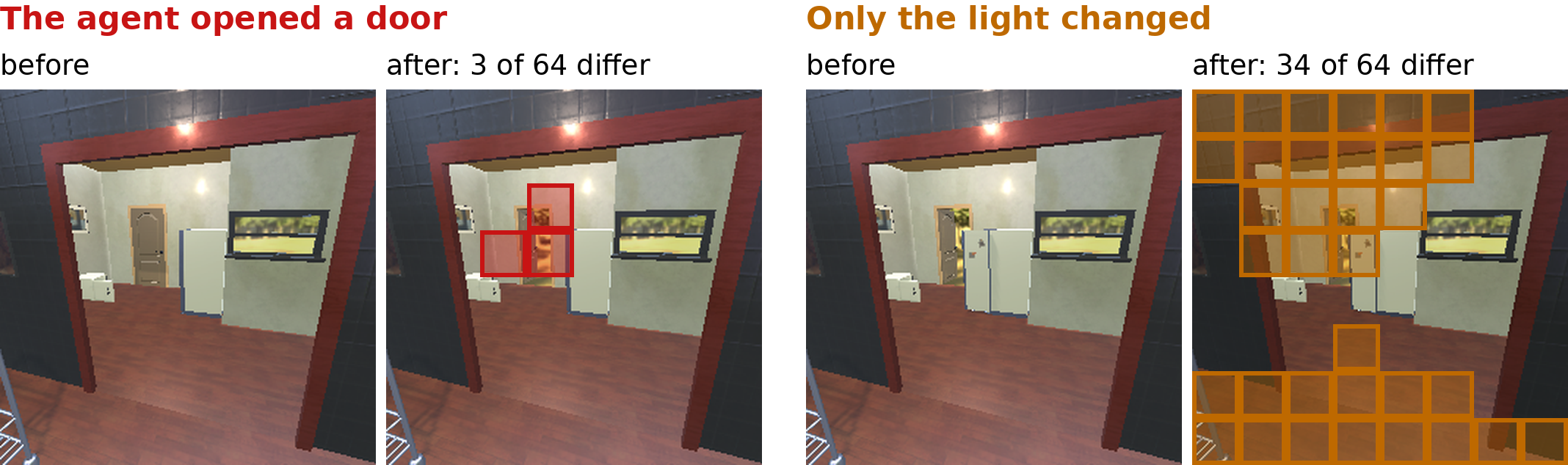}
\caption{\textbf{Did the world change, or only the light?} Frames from a simulated house; boxes mark patches whose pixels differ. The light changes far more patches than the door does: the size of a difference does not say what caused it.}
\label{fig:hook}
\end{figure}

\section{Introduction}
\label{sec:intro}

A household robot returns to a room it mapped an hour ago. Did someone move the mug, or did the afternoon sun change the light? A world model trained to predict its next observation answers both with the same signal: a large prediction error. Prediction error measures how far an observation is from what the model expected. It does not say why (Figure~\ref{fig:hook}).

This matters because surprise is how predictive world models are read out. Violation-of-expectation tests read intuitive physics off surprise~\citep{garrido2025intuitive,bordes2025intphys2}. JEPA world models plan, and are evaluated, by predicting latent futures~\citep{assran2025vjepa2,zhou2024dinowm,maes2026lewm}. Counterfactual world models define the effect of an action through differences of predictions, and call what the model did not predict a disturbance~\citep{balestriero2026cfwm}. In each case the residual is treated as information about the world. We ask when that is justified, and what it takes to make it so.

\paragraph{Prediction error is not change.} World change (an object moved by someone else) and appearance change (lighting, exposure, dust) are both exogenous to the agent's own motion. They therefore enter the prediction error in the same way. In a linear-Gaussian model, prediction-only training does not guarantee telling them apart (Section~\ref{sec:problem}). This is the familiar content-style non-identifiability~\citep{locatello2019challenging,vonkugelgen2021content}, now in the residual of a world model. The failure also appears in practice: V-JEPA~2~\citep{assran2025vjepa2} is more surprised by a lighting change than by a moved object once the camera has turned.

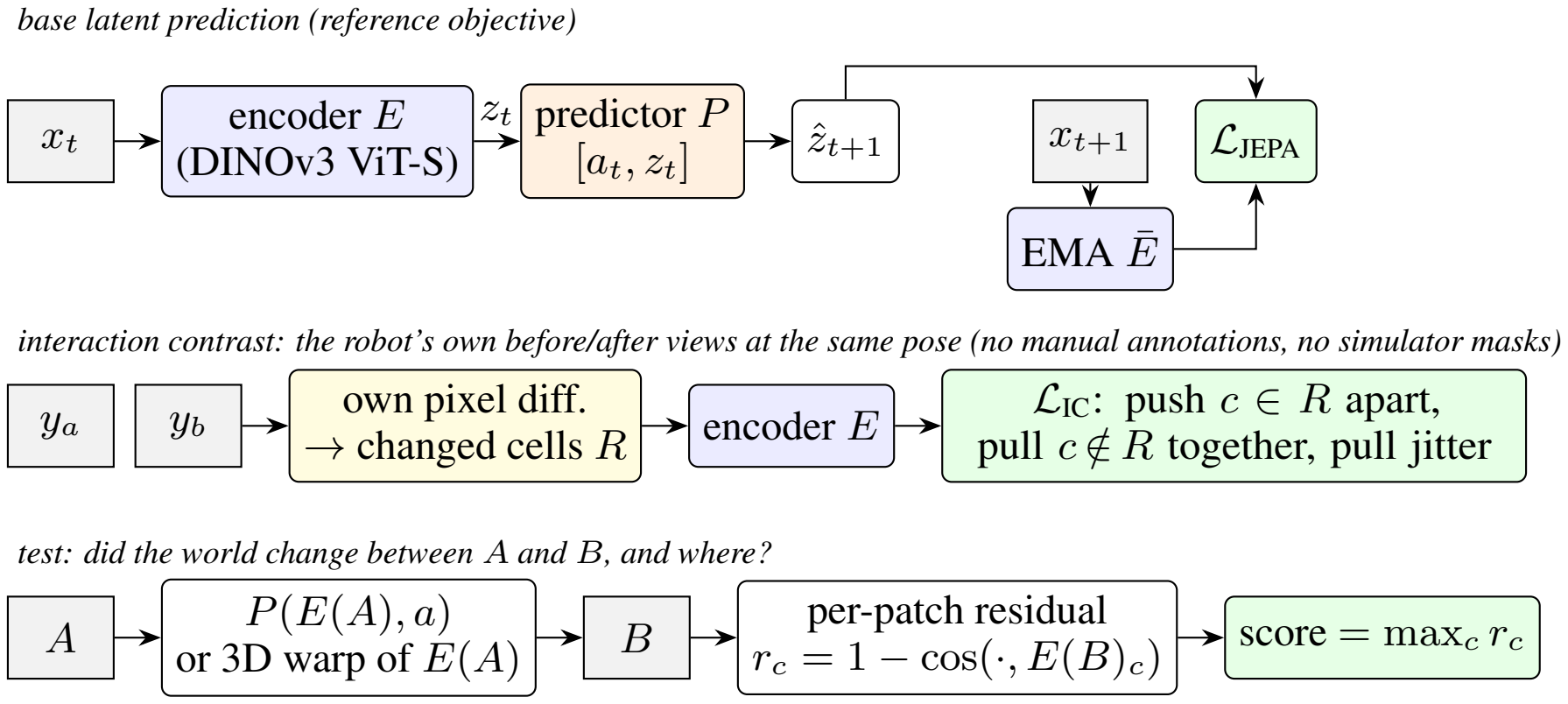
\begin{figure}[t]
\centering
\begin{tikzpicture}[
  font=\footnotesize, >=Stealth,
  box/.style={draw, rounded corners=2pt, minimum height=0.62cm, align=center, inner sep=3pt},
  enc/.style={box, fill=blue!8},
  pred/.style={box, fill=orange!12},
  loss/.style={box, fill=green!10},
  img/.style={draw, minimum width=0.8cm, minimum height=0.62cm, fill=gray!10}]
\node[img] (xt) at (0,0) {$x_t$};
\node[enc, right=0.35cm of xt] (e1) {encoder $E$\\(DINOv3 ViT-S)};
\node[pred, right=0.35cm of e1] (p) {predictor $P$\\$[a_t, z_t]$};
\node[box, right=0.35cm of p] (zh) {$\hat z_{t+1}$};
\node[img, right=1.0cm of zh] (xt1) {$x_{t+1}$};
\node[enc, below=0.18cm of xt1] (ema) {EMA $\bar E$};
\node[loss, right=0.35cm of xt1] (lj) {$\mathcal{L}_{\text{JEPA}}$};
\draw[->] (xt) -- (e1); \draw[->] (e1) -- node[above]{$z_t$} (p); \draw[->] (p) -- (zh);
\draw[->] (zh.north) -- ++(0,0.25) -| (lj.north); \draw[->] (xt1) -- (ema); \draw[->] (ema.east) -| (lj.south);
\node[anchor=west, font=\scriptsize\itshape] at (-0.45,0.9) {base latent prediction (reference objective)};
\node[img] (ya) at (0,-2.15) {$y_a$};
\node[img, right=0.15cm of ya] (yb) {$y_b$};
\node[box, right=0.35cm of yb, fill=yellow!15] (mask) {own pixel diff.\\$\to$ changed cells $R$};
\node[enc, right=0.35cm of mask] (e2) {encoder $E$};
\node[loss, right=0.35cm of e2, text width=4.2cm] (lic) {$\mathcal{L}_{\text{IC}}$: push $c\!\in\!R$ apart,\\ pull $c\!\notin\!R$ together, pull jitter};
\draw[->] (yb) -- (mask); \draw[->] (mask) -- (e2); \draw[->] (e2) -- (lic);
\node[anchor=west, font=\scriptsize\itshape] at (-0.45,-1.53) {interaction contrast: the robot's own before/after views at the same pose (no manual annotations, no simulator masks)};
\node[img] (A) at (0,-3.75) {$A$};
\node[box, right=0.35cm of A] (pa) {$P(E(A), a)$\\or 3D warp of $E(A)$};
\node[img, right=0.35cm of pa] (B) {$B$};
\node[box, right=0.35cm of B] (r) {per-patch residual\\$r_c = 1-\cos(\cdot,E(B)_c)$};
\node[loss, right=0.35cm of r] (s) {score $=\max_c r_c$};
\draw[->] (A) -- (pa); \draw[->] (pa) -- (B); \draw[->] (B) -- (r); \draw[->] (r) -- (s);
\node[anchor=west, font=\scriptsize\itshape] at (-0.45,-3.13) {test: did the world change between $A$ and $B$, and where?};
\end{tikzpicture}
\caption{\textbf{Interaction contrast.} Top: the base world model, the reference objective of every world-model comparison. Middle: the one added term, computed from the robot's own before/after views; the changed cells come from its pixel difference. Bottom: at test time the change score is the largest per-patch residual between the predicted (or 3D-warped) and the observed view.}
\label{fig:method}
\end{figure}

\paragraph{What separates them.} Identifiability returns with paired supervision~\citep{vonkugelgen2021content,brehmer2022weakly}. One kind of pair differs only by a world change, with the changed region known; the other differs only by nuisance. A robot obtains the first kind for free. When it opens a drawer or moves an object, it knows the world changed, and its own before/after pixel difference says where. We turn this into one training term for an action-conditioned patch JEPA, called \emph{interaction contrast} (IC). IC pushes apart the patches the robot changed and pulls together the patches it did not. It also pulls together photometric copies of the same view (Figure~\ref{fig:method}). It needs no manual annotations, simulator masks or extra loss weights.

\begin{figure}[t]
\centering
\includegraphics[width=\linewidth]{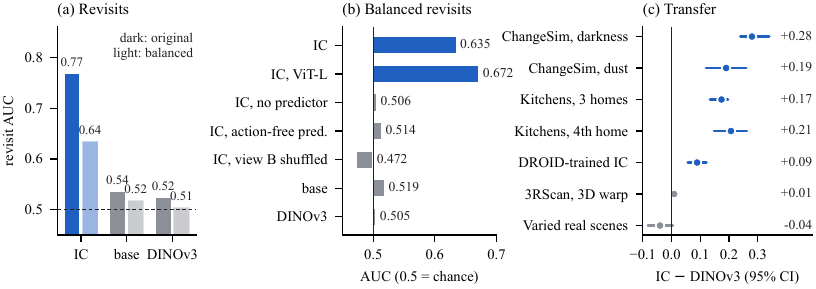}
\caption{\textbf{Main results at a glance.} (a)~Revisit AUC in held-out simulated houses, on the original test and on the balanced test where the new view alone gives AUC 0.5 (Tables~\ref{tab:main} and~\ref{tab:balanced}). (b)~On the balanced test, IC rises above chance only with its action-conditioned predictor; with view B taken from another pair it falls to chance. (c)~Transfer: IC minus DINOv3 with 95\% intervals; blue marks intervals that exclude zero (Sections~\ref{sec:real} and~\ref{sec:droid}).}
\label{fig:summary}
\end{figure}

\paragraph{What we find.} The test that matters is change the robot did \emph{not} cause. We evaluate on a ladder that runs from held-out simulated houses to an unseen simulator, real kitchens, real rescans and real robot video. We report four findings (Figure~\ref{fig:summary}).
\begin{enumerate}
\item \textbf{Localized change supervision makes the residual track change.} In held-out houses, IC raises revisit AUC from 0.54 to 0.77 and beats every world-model baseline by $+0.22$ to $+0.35$. On a balanced test where the new view alone carries no answer, IC with its action-conditioned predictor still reaches 0.64 (0.67 with ViT-L). Every model without change supervision stays at chance. Marking the same number of cells in the wrong place scores below no IC at all: the signal is \emph{where} the change is.
\item \textbf{It transfers where nuisance is the problem.} In an unseen warehouse simulator, every baseline ranks darkened unchanged patches above real changes; IC does not ($+0.28$ AUC over DINOv3). On real kitchen videos, IC trained only in simulation beats DINOv3 by $+0.17$ cell AUC. The gap survives hand masking, blur and size splits.
\item \textbf{After camera motion, the prediction must be geometric.} Without 3D warping, every model is near chance on unseen-room revisits. A training-free 3D warp acts as a geometric action-conditioned predictor. With it, IC beats the equally treated base model by $+0.07$ on unseen rooms and $+0.02$ on real rescans.
\item \textbf{Acting supplies the pairs; knowing which pairs you caused matters when nuisance is strong.} We compare an \emph{active} learner, which knows which pairs it caused, with a \emph{passive} one that sees the same frames but labels every pair by its pixel difference. In simulation, lighting changes the whole image, so pixel differences label light as change and the active learner wins ($+0.14$). In real robot video (DROID), exposure barely changes between frames. There pixel differences are already good labels, and the robot's pairs add $+0.09$ AUC over DINOv3 with either learner.
\end{enumerate}

\paragraph{Contributions.} (i) We frame change detection as a test of what a world model's residual means, and show why prediction alone falls short (Section~\ref{sec:problem}). (ii) We propose a training signal: localized before/after pairs that a robot collects by acting, used through one added term (Sections~\ref{sec:method} and~\ref{sec:kill}). (iii) We build a graded evaluation from simulation to real robot video, with equal-treatment baselines, kill tests and controls fixed in advance (Sections~\ref{sec:setup}--\ref{sec:droid}).

\section{Related work}
\label{sec:related}

\textbf{JEPA world models and surprise.} Joint-embedding predictive architectures predict in latent space~\citep{lecun2022path,balestriero2025lejepa}; action-conditioned versions plan in that space~\citep{assran2025vjepa2,zhou2024dinowm,maes2026lewm}. Latent surprise probes intuitive physics~\citep{garrido2025intuitive,bordes2025intphys2} and acts as a density~\citep{balestriero2025gaussian}. Latent-prediction encoders degrade most gracefully under corrupted frames~\citep{alrasheed2026latent}; we ask whether their residual tells corruption from change. Counterfactual world models~\citep{balestriero2026cfwm} define an action's effect by differences of predictions. Their disturbance term is the revisit residual we evaluate. We show that it conflates world change with nuisance, and what separates them.

\textbf{Identifiability from pairs and interventions.} Paired views that share content and differ in style identify content up to an invertible map~\citep{vonkugelgen2021content}; without such structure, disentanglement is not identifiable~\citep{locatello2019challenging}. Interventions identify causal latents~\citep{lippe2022citris,brehmer2022weakly,ahuja2023interventional}, and action-induced variation gives identifiability more generally~\citep{iact2026}. \citet{klindt2026lejepaworld} ask when LeJEPA recovers world latents. Proposition~\ref{prop:main} applies the paired-view result to the residual, with pairs from the agent's actions.

\textbf{Action-aware and nuisance-aware JEPAs.} Do-JEPA~\citep{resani2026dojepa} is the closest method. It uses counterfactual-action latent differences with invariance losses, but does not address appearance nuisance, change detection or revisits, and has no public code. DWM~\citep{dwm2026} splits action-driven from action-invariant dynamics, MotionJEPA~\citep{karmann2026motionjepa} adds a slow-feature bias, and CI-JEPA~\citep{cijepa2026} predicts latent deltas under designed edits; we re-implement DWM and MotionJEPA as baselines. ReCoRe~\citep{poudel2024recore} trains appearance-invariant world models, causal delta embeddings~\citep{alimisis2026cde} represent interventions, ACPC~\citep{an2026acpc} measures how a perturbation alters rollouts, and Sensorimotor World Models~\citep{ivashkov2026sensorimotor} bias toward controllable factors.

\textbf{Controllable versus exogenous factors.} Exogenous block MDPs and multi-step inverse models keep only the latent state that actions affect~\citep{efroni2022exbmdp,lamb2023acstate}, and denoised MDPs split latents by controllability and reward~\citep{wang2022denoised}. Curiosity driven by prediction error is captured by unpredictable but irrelevant inputs~\citep{burda2019curiosity}. Change detection needs a different split: a moved object and a dimmed light are both exogenous, yet one must be kept and the other discarded. IC therefore uses the agent's actions only as a source of labelled pairs.

\textbf{Scene change detection.} Supervised detectors find changes across viewpoint and lighting~\citep{sachdeva2023cyws3d}; benchmarks cover warehouses~\citep{park2021changesim}, indoor rescans~\citep{wald2019rio} and rearrangement~\citep{weihs2021rearrangement}. GOLDILOCS~\citep{friedlander2026goldilocs} detects changes zero-shot by reconstructing the image pair in 3D. MapShift~\citep{sinha2026mapshift} edits ProcTHOR houses after exploration and scores whether plans adapt; we score the change signal itself. CosimNet~\citep{guo2018cosimnet} uses the same location-wise push/pull loss with dense change labels; IC takes its labels from the robot's own interactions and adds latent prediction. DSP~\citep{ramkumar2022dsp} and EMPLACE~\citep{alpherts2025emplace} learn change features from temporal pairs, then fine-tune a detector.

\section{Prediction error is not change}
\label{sec:problem}

\textbf{Change attribution under viewpoint variation.} An agent sees view $A$, acts (turns, moves), and later sees view $B$. In between, the world may have changed (an object moved by someone else), the appearance may have changed (lighting, exposure, dust), or both. \emph{Revisit change detection} asks, from $(A, a, B)$, whether the world changed and where. A world model with encoder $E$ and action-conditioned predictor $P$ gives each patch the residual $r_c = 1-\cos\big(P(E(A),a)_c,\,E(B)_c\big)$. The pair score is $\max_c r_c$. \emph{Same-pose} detection is the special case without camera motion.

\textbf{A linear-Gaussian account.} Let observations be $x = M_w w + M_n n + M_e e + \varepsilon$. Here $w\in\mathbb{R}^k$ is the world state, $n\in\mathbb{R}^m$ the nuisance and $e$ the ego state, and $M=[M_w\;M_n\;M_e]$ has full column rank. Between two views, $w$ changes by $\delta w$ (rarely, and not because of the agent's motion) and $n$ by $\delta n$ (often). Both are exogenous to the action. The agent's own changes move a subspace $R$ of the world coordinates ($\dim R=r$). Nuisance pairs re-draw a subspace $C$ of the nuisance coordinates ($\dim C=c$). Interaction contrast pulls the codes of a nuisance pair together. It keeps the codes of a self-caused pair at least a margin $\gamma$ apart per unit of change.
\begin{proposition}[proof in Appendix~\ref{app:theory}]
\label{prop:main}
\leavevmode
\begin{itemize}\setlength{\itemsep}{1pt}
\item[(a)] \textbf{Prediction alone does not guarantee separation.} \emph{Intuition: if light and a world change behave alike, the transitions cannot say which is which.} If a world coordinate and a nuisance coordinate have the same statistics, including their response to actions, exchanging them leaves the distribution of observed transitions $(x_t,a_t,x_{t+1})$ unchanged. Any score learned from these transitions alone then ranks changes of the one above changes of the other with AUC at most $1/2$ under one of the two labellings.
\item[(b)] \textbf{Pushed changes and covered nuisance are separated} (sufficient, in the idealised model). \emph{Intuition: what the robot pushed apart stays apart, and what it pulled together is ignored.} Every linear encoder $F$ that satisfies both contrast terms has $FM_nv=0$ for $v\in C$ and $\|FM_wu\|\ge\gamma\|u\|$ for $u\in R$. Without noise, a pushed world change leaves a positive residual and a covered nuisance change leaves none. If $r=k$ and $c=m$, the code discards $n$ and is injective in $w$.
\item[(c)] \textbf{Nothing is guaranteed off coverage.} \emph{Intuition: a nuisance the pairs never showed can still look like change.} Such encoders also exist that respond to an uncovered nuisance direction more strongly than to any bounded world change, and that ignore an unpushed world direction.
\end{itemize}
\end{proposition}
Part (b) is the paired-view argument of \citet{vonkugelgen2021content} applied to the residual; parts (a) and (c) say what the training signal must contain, and we claim no new identifiability result. In a five-seed simulation, prediction-only training gives world-vs-nuisance AUC $0.50$ with either predictor, and adding the paired term gives $0.966$ while keeping world-state $R^2$ at $0.997$.

With half of the nuisance directions covered, the full term reaches $0.83$, the version without push $0.74$ and the version without nuisance pairs $0.70$; with none covered, the version without push is at chance. A planned sweep over 25 settings shows that separation depends mainly on nuisance coverage. The number of world directions moved matters when coverage is low: with no coverage, moving more of them raises AUC from 0.505 to 0.703 (Table~\ref{tab:ident_sweep}).

\textbf{A large video world model confuses light with change.} We read V-JEPA~2 (ViT-L, frozen) with its own surprise: the predictor's L1 error on clips $[A,A,B,B]$. Without camera motion, surprise prefers real changes over lighting changes (AUC 0.78 in held-out houses, 0.66 in unseen rooms). After a $30^\circ$ turn, it prefers lighting changes (0.40 and 0.39) and is at chance for change versus no change (Appendix Table~\ref{tab:vjepa}). Two-frame clips are off-distribution for a video model, so this shows a failure mode under our protocol, not V-JEPA~2's behaviour on native video.

\section{Interaction contrast}
\label{sec:method}

\textbf{Base world model.} The encoder is DINOv3 ViT-S/16~\citep{simeoni2025dinov3} with its last two blocks trainable. A token head (linear $384{\to}256$, two transformer layers) gives an $8{\times}8$ grid of 256-d tokens $z$. The predictor is a four-layer transformer over $[a_t, z_t]$ that predicts $z_{t+1}$. Targets come from an EMA encoder $\bar E$ (momentum 0.996). The base loss is
\begin{equation}
\mathcal{L}_{\text{JEPA}} = \tfrac{1}{64}\textstyle\sum_c \big(1-\cos(\hat z_{t+1,c}, \bar z_{t+1,c})\big) + \tfrac{1}{D}\sum_j \max\!\big(0,\,1-\sqrt{\mathrm{Var}(z_{\cdot j})+\epsilon}\big).
\end{equation}

\textbf{Self-caused pairs.} When the robot interacts with an object (open/close, toggle, move, remove), it keeps the views $y_a,y_b$ taken from the same pose just before and after. The changed region comes from its own pixel difference. A pixel changed if its mean absolute RGB difference exceeds $20/255$; a cell of the $8{\times}8$ grid changed if more than 3\% of its pixels did. No simulator masks or labels are used. Lamp switches act on an object, so their pairs (563 of 14,998) count as self-caused; training without them changes nothing ($+0.000$~[$-0.012$, 0.013] on revisits).

\textbf{The term.} With $d_c = 1-\cos(E(y_a)_c, E(y_b)_c)$, changed cells $R$, unchanged cells $U$ and a photometric jitter $\tilde y_a$ of $y_a$ (brightness $\times[0.5,1.5]$, contrast $\times[0.7,1.3]$, per-channel gain $\times[0.85,1.15]$):
\begin{equation}
\mathcal{L}_{\text{IC}} = \underbrace{\tfrac{1}{|R|}\textstyle\sum_{c\in R}\max(0,\,0.5-d_c)}_{\text{push: what I changed}}
+ \underbrace{\tfrac{1}{|U|}\textstyle\sum_{c\in U} d_c}_{\text{pull: what I did not}}
+ \underbrace{\tfrac{1}{64}\textstyle\sum_c \big(1-\cos(E(y_a)_c, E(\tilde y_a)_c)\big)}_{\text{pull: nuisance}}.
\end{equation}
The total loss is $\mathcal{L}_{\text{JEPA}}+\mathcal{L}_{\text{IC}}$. Half of each batch comes from self-caused pairs, and there are no extra loss weights. The margin (0.5) and the pixel thresholds were fixed before any evaluation. A post-hoc sweep (seed 0) moves same-pose AUC only between 0.928 and 0.964 (Appendix~\ref{app:extra}).

\textbf{Readout.} A pair is scored by the largest per-patch residual between the prediction from $A$ and the encoding of $B$ (revisit), or by the largest per-patch distance (same pose). For unseen rooms and real scans, we can replace the learned predictor by a training-free 3D warp. The warp moves $A$'s backbone tokens into $B$'s view using metric depth and the camera motion, and only cells seen in both views are compared. It is applied identically to every model.

\section{Experimental setup}
\label{sec:setup}

\textbf{Training data.} The robot explores ProcTHOR houses~\citep{deitke2022procthor} in AI2-THOR~\citep{kolve2017ai2thor}. It records $256{\times}256$ frames with its camera actions (move 0.25\,m, turn $30^\circ$) and its interactions. In 30\% of steps an object covering at least 0.5\% of the frame changes (76,800 frames). A second simulator, PyBullet~\citep{coumans2016pybullet}, gives tabletop scenes with an orbiting camera and random-URDF objects (0--799 train, 800--999 test). It yields 69,729 frames with self-caused remove, move and recolour changes and re-lighting. ``Mixed'' models train on both simulators. Section~\ref{sec:droid} describes the DROID data.

\textbf{Evaluation ladder.} Six tests run from held-out ProcTHOR houses (revisits after a $30^\circ$ turn and a 0.25\,m step) to real SceneDiff videos and 3RScan rescans; none is used for training (Table~\ref{tab:ladder}).

\textbf{Baselines.} All world-model baselines share the encoder, predictor, data and 12k-step schedule of Figure~\ref{fig:method}; only the objective differs. \emph{base} is the action-conditioned world model to which IC adds one term; the caption of Table~\ref{tab:main} gives a one-line key for every other model. \emph{DWM}~\citep{dwm2026} and \emph{MotionJEPA}~\citep{karmann2026motionjepa} are re-implemented, and none of five MotionJEPA loss weights reaches base (Appendix~\ref{app:extra}). \emph{DINOv3} uses raw patches. We also report V-JEPA~2 surprise (Section~\ref{sec:problem}), trivial pixel/feature scores, and the supervised detector CYWS-3D~\citep{sachdeva2023cyws3d}.

\textbf{Protocol.} Training uses 12k steps, batch 64 and AdamW (lr $3{\times}10^{-4}$, weight decay 0.05, one-cycle), with three seeds per condition. Each ViT-S run takes about 20 minutes on one NVIDIA H200; all 197 logged runs, pilots included, took about 190 GPU hours. Code, pair lists and per-pair scores will be released with the paper. The primary metric is revisit AUC, change vs.\ no change (401 vs.\ 800 pairs). Secondary metrics are change vs.\ lighting (401 vs.\ 800), cell AUC (which patches changed) and localisation (whether the top-scoring patch changed). Intervals are 95\% bootstraps over houses (2,000 resamples), with a model's three seeds averaged inside each resample; $^*$: the interval excludes zero. Tests called \emph{planned} had their decision rules written and hashed before any result existed (Appendix~\ref{app:prereg}).

\section{Results in simulation}
\label{sec:sim}

\subsection{Localized change supervision improves change discrimination}

\begin{table}[t]
\centering\small
\caption{\textbf{Held-out ProcTHOR houses}, AUC, mean of three seeds. Same pose: real change vs.\ lighting; revisit: change vs.\ no change; vs.\ light: revisit change vs.\ lighting. Right: IC minus each model with 95\% house-bootstrap interval (for the seven trained world models all exclude zero, and every per-seed difference has the same sign). CYWS-3D is trained on change labels and uses its own 3D registration on revisits. Key (all share encoder, predictor, data and schedule): \emph{base} = action-conditioned JEPA; \emph{AVL} = base + augmentation-invariant prediction; \emph{frozen encoder} = base with DINOv3 frozen; \emph{full labels} = base + world-action labels; \emph{DWM}, \emph{MotionJEPA} = published objectives; \emph{action-free} = video JEPA without actions.}
\label{tab:main}
\begin{tabular}{@{}lccc@{\hspace{1.2em}}cc@{}}
\toprule
& \multicolumn{3}{c}{AUC} & \multicolumn{2}{c}{IC $-$ model} \\
Model & same pose & revisit & vs.\ light & same pose & revisit \\
\midrule
\rowcolor{icrow}\textbf{Interaction contrast (ours)} & \textbf{0.956} & \textbf{0.769} & \textbf{0.769} & & \\
AVL & 0.850 & 0.544 & 0.548 & $+0.107$ {\scriptsize[0.080, 0.133]} & $+0.225$ {\scriptsize[0.173, 0.273]} \\
frozen encoder & 0.807 & 0.498 & 0.494 & $+0.150$ {\scriptsize[0.121, 0.178]} & $+0.271$ {\scriptsize[0.210, 0.329]} \\
full labels & 0.801 & 0.542 & 0.541 & $+0.155$ {\scriptsize[0.124, 0.185]} & $+0.228$ {\scriptsize[0.174, 0.278]} \\
base & 0.800 & 0.537 & 0.535 & $+0.157$ {\scriptsize[0.125, 0.187]} & $+0.232$ {\scriptsize[0.179, 0.281]} \\
DWM & 0.780 & 0.541 & 0.539 & $+0.176$ {\scriptsize[0.144, 0.207]} & $+0.229$ {\scriptsize[0.178, 0.275]} \\
MotionJEPA & 0.660 & 0.435 & 0.431 & $+0.296$ {\scriptsize[0.261, 0.328]} & $+0.335$ {\scriptsize[0.281, 0.386]} \\
action-free & 0.489 & 0.417 & 0.386 & $+0.467$ {\scriptsize[0.424, 0.506]} & $+0.352$ {\scriptsize[0.297, 0.406]} \\
\midrule
CYWS-3D (supervised) & 0.944 & 0.694 & 0.686 & $+0.013$ {\scriptsize[$-$0.007, 0.033]} & $+0.075$ {\scriptsize[0.020, 0.128]} \\
\bottomrule
\end{tabular}
\end{table}

IC is the best model on both tasks (Table~\ref{tab:main}), and revisits are where the others fail. No world-model baseline exceeds 0.55 on revisits, whereas IC reaches 0.77. Giving the predictor the labels of every world action adds nothing over base ($+0.001$ same pose): the gain comes from knowing \emph{where} the change is. Lighting changes after camera motion are as hard for the baselines as no change at all, while IC separates both from real changes (0.769). Appendix Figure~\ref{fig:resid} shows typical residual maps.

On same-pose pairs, much of the separation is already in a good encoder: a trivial score on raw DINOv3 patches reaches 0.927, but no trivial score exceeds 0.57 on revisits. CYWS-3D is level with IC same pose (0.944, $+0.013$~[$-0.007$, 0.033]) and behind it on revisits (0.694, IC $+0.075^*$). With ViT-B/L encoders, IC reaches 0.823 and 0.833 on revisits; base stays at 0.53 (Table~\ref{tab:size}).

\subsection{What the signal must contain}
\label{sec:kill}

\textbf{The pairs must mark where the change is.} The same number of changed cells in the wrong place scores 0.411 on revisits, below no IC at all (0.537; Appendix Table~\ref{tab:kill}). Consecutive stream frames also contain changes, but on revisits they fall $0.185$~[0.134, 0.235]$^*$ short of IC. Without the push term IC drops to 0.473, and without the pull on unchanged cells to 0.644. The jitter term adds little, because unchanged cells of self-caused pairs already differ in lighting and noise (Appendix~\ref{app:extra}). With 10\%, 30\% or 50\% of steps containing an external change, IC leads base by $+0.21$ to $+0.23$ on revisits. \emph{Takeaway: IC learns where the world changed, not merely that it changed.}

\textbf{Knowing which pairs it caused matters in simulation.} A planned passive-learner control tests this. Both learners see the same self-caused change pairs and simulator-rendered lighting pairs, with no jitter term. The \emph{active} learner knows it did not act on the lighting pairs and pulls every cell. The \emph{passive} learner must label every pair by pixel difference. Active beats passive by $+0.263$~[0.230, 0.295]$^*$ same pose (0.973 vs.\ 0.710). Normalising brightness before differencing closes about half of the gap, but active still leads by $+0.140$~[0.117, 0.164]$^*$ (0.833), passing the planned $\geq0.05$ rule. \emph{Takeaway: under strong lighting a pixel difference mislabels light as change, and the robot's record of its own actions is the better label.}

\textbf{The term trades a little prediction accuracy for fewer false alarms.} Detection barely moves across loss weights 0.3, 1 and 3 (revisit 0.784, 0.769, 0.752); we keep the untuned weight of 1. Latent prediction error on unchanged revisits rises from 0.031 to 0.068--0.076 (Appendix Table~\ref{tab:weights}). At the threshold that finds 80\% of real changes, IC fires on 44\% of unchanged revisits, against 73\% for base (Appendix Table~\ref{tab:alarms}). \emph{Takeaway: at equal recall, IC raises 40\% fewer false alarms than base.}

\textbf{The new view alone does not give the answer.} Most changes go from a default state to open, on or moved, so view B alone often reveals them. With every view A replaced by another pair's, IC still scores 0.714 on the original test (vs.\ 0.769). We therefore built a balanced test in the same held-out houses (Table~\ref{tab:balanced}, top). Each of 403 changes gets a control pair with the identical view B, preceded by a view A$'$ rendered after the change. A score from B alone then has AUC exactly 0.5. IC with its action-conditioned predictor reaches 0.635 ($+0.135$~[0.110, 0.163]$^*$ above chance), and every model without change supervision stays within 0.02 of chance. \emph{What this establishes:} B is identical within each change and control pair, so any score above 0.5 must come from comparing B with the remembered A. IC's 0.635 is thus a memory signal, while most of the original 0.769 came from B.

Two planned checks test the first view. With each view B swapped for another pair's, IC falls to 0.472~[0.430, 0.513], so its score comes from comparing A with B. A logistic probe trained on view A alone reaches 0.605 with IC's encoder, so a trained reader could extract some signal from A, but IC's residual does not. The score grows with the encoder (ViT-B 0.666, ViT-L 0.672; base stays at 0.51). It holds for opening, switching on and moving, not removals (0.538; Appendix~\ref{app:extra}).

\textbf{Memory needs both the pairs and a predictor; the loss form matters less.} Localized pairs make the encoder change-sensitive, and an action-conditioned world model brings A into B's viewpoint. Neither suffices alone (Table~\ref{tab:balanced}). In a $2{\times}2$ design of pairs and action conditioning, their interaction is $+0.111$~[0.087, 0.138]$^*$. A supervised change head, trained on the same pairs and masks with the same predictor, reaches 0.643 with its residual, level with IC ($-0.008$~[$-0.033$, 0.018]). Read out by its own head it reaches 0.610, and without the predictor it is at chance (0.500). \emph{Takeaway: the world model carries the earlier view into the new view; the contrast loss is one way to supply the pairs.}

\textbf{The residual makes a memory more accurate.} Suppose a robot can re-inspect only a quarter of the places it revisits, and answers questions such as ``is the fridge open?'' from memory elsewhere. Random choice of places answers 64.0\% of the balanced-test questions correctly, and an oracle 77.9\%. IC's residual gives 69.5\%, closing 40\% of that gap; base closes 4\% (64.5\%; IC $-$ base $+0.050$~[0.037, 0.065]$^*$). The supervised head is close to IC (68.3\%; IC $-$ head $+0.012$~[$-0.001$, 0.026]), and DINOv3 is level with random (64.3\%). A closed-loop patrol with accumulating changes is in Appendix~\ref{app:extra}. \emph{Takeaway: a change-tracking residual tells a robot where its memory is stale.}

\begin{table}[t]
\centering\small
\caption{\textbf{Balanced revisits.} Top: each change pair (A, B) has a control pair (A$'$, B) with the identical view B, where A$'$ is rendered after the change, so B alone gives AUC 0.5. Bottom: 403 + 403 pairs, 84 held-out houses, three seeds; IC $-$ model with 95\% house-bootstrap interval.}
\label{tab:balanced}
\begin{tikzpicture}[font=\scriptsize, >=Stealth,
  view/.style={draw, rounded corners=1pt, minimum width=1.75cm, minimum height=0.55cm, align=center, inner sep=1.5pt}]
\node[view, fill=gray!10] (a1) at (0,0) {view A\\drawer closed};
\node[view, fill=blue!10] (b1) at (3.3,0) {view B\\drawer open};
\draw[->] (a1) -- node[above, font=\tiny]{turn, step} (b1);
\node[anchor=east, font=\scriptsize\bfseries] at (-1.0,0) {change};
\node[view, fill=blue!10] (a2) at (0,-0.75) {view A$'$\\drawer open};
\node[view, fill=blue!10] (b2) at (3.3,-0.75) {view B\\same image};
\draw[->] (a2) -- node[above, font=\tiny]{same actions} (b2);
\node[anchor=east, font=\scriptsize\bfseries] at (-1.0,-0.75) {control};
\node[anchor=west, align=left, font=\scriptsize] at (4.45,-0.37) {B is identical in both rows: a score\\from B alone has AUC 0.5. Only a model\\that remembers A can tell the rows apart.};
\end{tikzpicture}

\vspace{4pt}
\begin{tabular}{@{}lcc@{}}
\toprule
Model & AUC & IC $-$ model \\
\midrule
\rowcolor{icrow}\textbf{IC} (encoder + action-conditioned predictor) & \textbf{0.635} & \\
\quad with ViT-B / ViT-L encoders & 0.666 / 0.672 & \\
\quad view B taken from another pair & 0.472 & $+0.163$ {\scriptsize[0.113, 0.214]}$^*$ \\
IC encoder, no predictor & 0.506 & $+0.129$ {\scriptsize[0.094, 0.171]}$^*$ \\
IC with an action-free predictor & 0.514 & $+0.121$ {\scriptsize[0.099, 0.147]}$^*$ \\
IC loss only, no prediction training & 0.494 & $+0.141$ {\scriptsize[0.105, 0.182]}$^*$ \\
base world model (prediction only) & 0.519 & $+0.116$ {\scriptsize[0.090, 0.144]}$^*$ \\
other six world-model baselines & 0.507--0.520 & \\
DINOv3 (no training) & 0.505 & $+0.130$ {\scriptsize[0.105, 0.160]}$^*$ \\
\midrule
supervised head on the same pairs, residual & 0.643 & $-0.008$ {\scriptsize[$-0.033$, 0.018]} \\
\quad read out by its head & 0.610 & $+0.025$ {\scriptsize[0.004, 0.046]}$^*$ \\
\quad head without the predictor & 0.500 & \\
\bottomrule
\end{tabular}
\end{table}

\section{Transfer: unseen simulators and real images}
\label{sec:real}

Figure~\ref{fig:summary}c summarises each transfer test as IC minus DINOv3.

\textbf{IC ignores darkness and dust in an unseen simulator.} ChangeSim warehouses were never seen in training. Almost every frame contains some change, so we score cells. Can a model rank changed cells under normal light above unchanged cells under darkness or dust? Every baseline ranks darkened unchanged cells above real changes (AUC 0.06--0.28); IC does not (0.54). IC beats DINOv3 by $+0.28$~[0.24, 0.34]$^*$ against darkness and $+0.19$~[0.12, 0.26]$^*$ against dust (sequence bootstrap). Within one condition, IC still leads in darkness ($+0.073^*$) and dust ($+0.057^*$). Without the push term, the transfer collapses (0.29 against darkness). \emph{Takeaway: what IC learned about light in one simulator carries to another.}

\textbf{Training on both simulators gives the best model in each.} Trained on THOR alone, IC does not transfer to PyBullet tabletops ($-0.08^*$ against base); trained on PyBullet alone, it transfers to THOR ($+0.23^*$). Trained on both, IC is best on every simulator same-pose test (0.860--0.970) and on THOR revisits (0.753). A prediction-only model trained on the same data reaches 0.525 there (IC $+0.228$~[0.183, 0.277]$^*$; Appendix~\ref{app:extra}). \emph{Takeaway: the pairs, not the extra data, make the difference.}

\textbf{In real kitchens, IC beats DINOv3 zero-shot.} We score the THOR-trained models zero-shot on the SceneDiff test set~\citep{scenediff}. The score was fixed in advance: per cell, one minus the best cosine match in the other view, with no depth and no predictor. Over all 250 pairs, IC and DINOv3 show no clear difference (0.668 vs.\ 0.643, $+0.025$~[$-0.015$, 0.059]). The subsets diverge. On \emph{kitchen} pairs (100 egocentric HD-EPIC videos~\citep{perrett2025hdepic} from three homes), IC beats DINOv3 by $+0.174$~[0.134, 0.196]$^*$ cell AUC over homes (0.728 vs.\ 0.553); base does not ($-0.016$).

Planned checks keep the gap (per-pair AUC, no hand cells, size and blur splits; Table~\ref{tab:kitchen}). The gain holds in each of the three homes (Table~\ref{tab:split_home}) and repeats in a fourth ($+0.207$~[0.148, 0.262]$^*$). Without its prediction loss, IC keeps less of it (0.694, $-0.034$~[$-0.047$, $-0.014$]$^*$), and the same holds on the other real sets (Appendix~\ref{app:extra}). \emph{Takeaway: a model trained only in simulation finds changes made by people in real kitchens, and its world-model objective adds to what the pairs teach.}

\textbf{In varied real scenes, IC finds changed objects better, but not changed cells.} On the \emph{varied} subset (150 pairs), IC does not beat DINOv3 ($-0.040$~[$-0.082$, 0.005] over pairs), and with participants as homes it is slightly worse (Table~\ref{tab:split_home}). New varied scenes again show no gain (Table~\ref{tab:more_homes}). On RC-3D~\citep{sachdeva2023cyws3d}, IC is worse ($0.596$ vs.\ 0.648, $-0.05^*$). Scored per object, however, IC finds the changed objects better in varied scenes too ($+0.046$~[0.024, 0.068]$^*$, Table~\ref{tab:object}). Its misses there involve content the other view does not show (Figure~\ref{fig:misses}). \emph{Takeaway: outside kitchens, IC's advantage is at the level of objects.}

\textbf{Real rescans after camera motion need geometry.} Without 3D geometry, every model, DINOv3 included, is near chance on unseen-room revisits (0.48--0.58). After a $30^\circ$ turn, the same image position shows a different surface. We therefore warp backbone tokens with metric depth: Depth Anything V2~\citep{yang2024dav2} on RoomR, and ground-truth depth and pose on 3RScan. The backbone raises a second issue. Fine-tuning DINOv3's last blocks on simulated images hurts real images, and a ten-fold lower backbone learning rate fixes this. We chose this setting after inspecting 3RScan, so 3RScan is not a clean test of it. Every world-model baseline gets the same setting (Appendix Table~\ref{tab:warp}). With equal treatment, IC beats base by $+0.072$~[0.052, 0.090]$^*$ on RoomR and $+0.021$~[0.007, 0.039]$^*$ on 3RScan. It also beats DINOv3 on RoomR, and is level with it on real rescans ($+0.009$~[$-0.005$, 0.022]). \emph{Takeaway: after camera motion, a geometric predictor is needed, and with one IC keeps its lead over equally treated world models.}

\section{Real robot video}
\label{sec:droid}

Can a robot's own interactions replace simulation? Before downloading any data, we fixed two tests: IC trained on real robot pairs must beat DINOv3 by at least $+0.02$, and it is compared with a passive learner on the same frames.

\textbf{Data.} We use 3,753 DROID episodes~\citep{khazatsky2024droid} (80 random shards, exterior cameras). An \emph{active} pair is two frames of the same camera spanning the robot's interaction. The arm is masked with Grounding DINO~\citep{liu2024groundingdino} and SAM~\citep{kirillov2023sam} and excluded from push and pull. Idle pairs, two frames before motion, are pulled entirely. The \emph{passive} control labels the same frame pairs by pixel difference alone. It has no arm mask and does not know which pairs are idle. Only the labels differ; architecture, loss and schedule are as in simulation, with three seeds.

\textbf{Result.} On SceneDiff, IC trained on DROID reaches 0.732 cell AUC against 0.643 for DINOv3 ($+0.089$~[0.057, 0.121]$^*$). It also beats the THOR-trained IC (0.668, $+0.064^*$). The passive learner does slightly better (0.740; active minus passive $-0.009$~[$-0.015$, $-0.001$]$^*$), so on real video the benefit comes from the pairs. On RC-3D, neither model beats DINOv3 (n.s.).

\textbf{Reading.} In DROID, exposure changes between frames are small (1--8\%), so a pixel difference is already a usable change label; in simulation, lighting changes the whole image. A planned $2{\times}2$ design finds that knowing which pairs are idle has no effect ($-0.001$~[$-0.004$, 0.001]) and that masking the arm accounts for most of the small gap ($-0.007$~[$-0.014$, 0.000]).

\section{Discussion and limitations}
\label{sec:limits}

\textbf{What this means for world models.} Neither prediction alone nor localized pairs alone made surprise track world change once the answer required memory; together they did. Methods that read world properties off surprise~\citep{garrido2025intuitive,balestriero2026cfwm} should state which nuisance directions their training pairs cover.

\textbf{Limitations.} Real-image gains hold in kitchens and with robot-video training, not in varied scenes or on RC-3D (Sections~\ref{sec:real}, \ref{sec:droid}). The learned predictor is tested in simulation, and on real rescans we use the geometric one. We use one encoder family at three sizes, and a re-inspection policy that beats a fixed schedule is future work. Change detection in homes needs consent and limited retention.

\section{Conclusion}
\label{sec:conclusion}

Prediction error tells a world model that something is different, not what changed. A robot's own before/after pairs make the residual track world change, from simulation to real kitchens and real robot video. When the answer requires memory, the pairs work only when the earlier view is carried into the new viewpoint, here by the action-conditioned world model.

\bibliographystyle{plainnat}
\bibliography{refs}

@article{lecun2022path,
  title={A path towards autonomous machine intelligence version 0.9. 2, 2022-06-27},
  author={LeCun, Yann and others},
  journal={Open Review},
  volume={62},
  number={1},
  pages={1--62},
  year={2022}
}

@article{assran2025vjepa2,
  title={V-jepa 2: Self-supervised video models enable understanding, prediction and planning},
  author={Assran, Mido and Bardes, Adrien and Fan, David and Garrido, Quentin and Howes, Russell and Muckley, Matthew and Rizvi, Ammar and Roberts, Claire and Sinha, Koustuv and Zholus, Artem and others},
  journal={arXiv preprint arXiv:2506.09985},
  year={2025}
}

@article{garrido2025intuitive,
  title={Intuitive physics understanding emerges from self-supervised pretraining on natural videos},
  author={Garrido, Quentin and Ballas, Nicolas and Assran, Mahmoud and Bardes, Adrien and Najman, Laurent and Rabbat, Michael and Dupoux, Emmanuel and LeCun, Yann},
  journal={arXiv preprint arXiv:2502.11831},
  year={2025}
}

@article{bordes2025intphys2,
  title={Intphys 2: Benchmarking intuitive physics understanding in complex synthetic environments},
  author={Bordes, Florian and Garrido, Quentin and Kao, Justine T and Williams, Adina and Rabbat, Michael and Dupoux, Emmanuel},
  journal={arXiv preprint arXiv:2506.09849},
  year={2025}
}

@article{zhou2024dinowm,
  title={Dino-wm: World models on pre-trained visual features enable zero-shot planning},
  author={Zhou, Gaoyue and Pan, Hengkai and LeCun, Yann and Pinto, Lerrel},
  journal={arXiv preprint arXiv:2411.04983},
  year={2024}
}

@article{maes2026lewm,
  title={Leworldmodel: Stable end-to-end joint-embedding predictive architecture from pixels},
  author={Maes, Lucas and Lidec, Quentin Le and Scieur, Damien and LeCun, Yann and Balestriero, Randall},
  journal={arXiv preprint arXiv:2603.19312},
  year={2026}
}

@article{balestriero2025lejepa,
  title={Lejepa: Provable and scalable self-supervised learning without the heuristics},
  author={Balestriero, Randall and LeCun, Yann},
  journal={arXiv preprint arXiv:2511.08544},
  year={2025}
}

@article{balestriero2025gaussian,
  title={Gaussian embeddings: How jepas secretly learn your data density},
  author={Balestriero, Randall and Ballas, Nicolas and Rabbat, Mike and LeCun, Yann},
  journal={arXiv preprint arXiv:2510.05949},
  year={2025}
}

@article{klindt2026lejepaworld,
  title={When Does LeJEPA Learn a World Model?},
  author={Klindt, David and LeCun, Yann and Balestriero, Randall},
  journal={arXiv preprint arXiv:2605.26379},
  year={2026}
}

@article{balestriero2026cfwm,
  title={Counterfactual World Models: JEPAs That Reason About" What If"},
  author={Balestriero, Randall and LeCun, Yann and Varaku, Kerda},
  journal={arXiv preprint arXiv:2611.24778},
  year={2026}
}

@article{ivashkov2026sensorimotor,
  title={Sensorimotor World Models: Perception for Action via Inverse Dynamics},
  author={Ivashkov, Petr and Balestriero, Randall and Sch{\"o}lkopf, Bernhard},
  journal={arXiv preprint arXiv:2606.20104},
  year={2026}
}

@article{karmann2026motionjepa,
  title={MotionJEPA: Preventing temporal feature collapse by capturing visual changes in latent space},
  author={Karmann, Markus and Li, Shile and Intern{\`o}, Christian and Andreis, Bruno and Klindt, David and Balestriero, Randall and Gu, Jindong and Torr, Philip and Zhang, Qi and Jiang, Peng-Tao and others},
  journal={arXiv preprint arXiv:2609.23881},
  year={2026}
}

@article{dwm2026,
  title={DWM: Separating World Effects from Actions in Latent World Models},
  author={Zhang, Yi-Ge and Du, Tianqi and Zhang, Qi and Wang, Yisen},
  journal={arXiv preprint arXiv:2607.18715},
  year={2026}
}

@article{resani2026dojepa,
  title={Do-JEPA: From masking to intervention in latent world models},
  author={Resani, Hossein and Shi, Javen Qinfeng},
  journal={arXiv preprint arXiv:2609.37378},
  year={2026}
}

@article{iact2026,
  title={I Act Therefore I Am: When Is JEPA's Action-Conditioning Enough to Learn Causal Mechanisms?},
  author={Liu, Yuhang and Huang, Zhuo and Shi, Javen Qinfeng},
  journal={arXiv preprint arXiv:2609.31161},
  year={2026}
}

@article{cijepa2026,
  title={CI-JEPA: A Counterfactual Analysis of Latent Representations in Joint-Embedding Predictive Architectures for Self-Supervised Learning},
  author={Dutta, Mintu and Vyas, Ritesh and others},
  journal={arXiv preprint arXiv:2610.05043},
  year={2026}
}

@inproceedings{lippe2022citris,
  title={Citris: Causal identifiability from temporal intervened sequences},
  author={Lippe, Phillip and Magliacane, Sara and L{\"o}we, Sindy and Asano, Yuki M and Cohen, Taco and Gavves, Stratis},
  booktitle={International Conference on Machine Learning},
  pages={13557--13603},
  year={2022},
  organization={PMLR}
}

@article{brehmer2022weakly,
  title={Weakly supervised causal representation learning},
  author={Brehmer, Johann and De Haan, Pim and Lippe, Phillip and Cohen, Taco S},
  journal={Advances in Neural Information Processing Systems},
  volume={35},
  pages={38319--38331},
  year={2022}
}

@inproceedings{ahuja2023interventional,
  title={Interventional causal representation learning},
  author={Ahuja, Kartik and Mahajan, Divyat and Wang, Yixin and Bengio, Yoshua},
  booktitle={International conference on machine learning},
  pages={372--407},
  year={2023},
  organization={PMLR}
}

@article{vonkugelgen2021content,
  title={Self-supervised learning with data augmentations provably isolates content from style},
  author={Von K{\"u}gelgen, Julius and Sharma, Yash and Gresele, Luigi and Brendel, Wieland and Sch{\"o}lkopf, Bernhard and Besserve, Michel and Locatello, Francesco},
  journal={Advances in neural information processing systems},
  volume={34},
  pages={16451--16467},
  year={2021}
}

@inproceedings{locatello2019challenging,
  title={Challenging common assumptions in the unsupervised learning of disentangled representations},
  author={Locatello, Francesco and Bauer, Stefan and Lucic, Mario and Raetsch, Gunnar and Gelly, Sylvain and Sch{\"o}lkopf, Bernhard and Bachem, Olivier},
  booktitle={international conference on machine learning},
  pages={4114--4124},
  year={2019},
  organization={PMLR}
}

@inproceedings{sachdeva2023cyws3d,
  title={The change you want to see (now in 3d)},
  author={Sachdeva, Ragav and Zisserman, Andrew},
  booktitle={2023 IEEE/CVF International Conference on Computer Vision Workshops (ICCVW)},
  pages={2052--2061},
  year={2023},
  organization={IEEE}
}

@inproceedings{park2021changesim,
  title={Changesim: Towards end-to-end online scene change detection in industrial indoor environments},
  author={Park, Jin-Man and Jang, Jae-Hyuk and Yoo, Sahng-Min and Lee, Sun-Kyung and Kim, Ue-Hwan and Kim, Jong-Hwan},
  booktitle={2021 IEEE/RSJ International Conference on Intelligent Robots and Systems (IROS)},
  pages={8578--8585},
  year={2021},
  organization={IEEE}
}

@inproceedings{wald2019rio,
  title={Rio: 3d object instance re-localization in changing indoor environments},
  author={Wald, Johanna and Avetisyan, Armen and Navab, Nassir and Tombari, Federico and Nie{\ss}ner, Matthias},
  booktitle={2019 IEEE/CVF International Conference on Computer Vision (ICCV)},
  pages={7657--7666},
  year={2019},
  organization={IEEE}
}

@article{kolve2017ai2thor,
  title={Ai2-thor: An interactive 3d environment for visual ai},
  author={Kolve, Eric and Mottaghi, Roozbeh and Han, Winson and VanderBilt, Eli and Weihs, Luca and Herrasti, Alvaro and Deitke, Matt and Ehsani, Kiana and Gordon, Daniel and Zhu, Yuke and others},
  journal={arXiv preprint arXiv:1712.05474},
  year={2017}
}

@inproceedings{deitke2022procthor,
  author    = {Deitke, Matt and VanderBilt, Eli and Herrasti, Alvaro and Weihs, Luca and Ehsani, Kiana and Salvador, Jordi and Han, Winson and Kolve, Eric and Kembhavi, Aniruddha and Mottaghi, Roozbeh},
  title     = {{ProcTHOR}: Large-Scale Embodied {AI} Using Procedural Generation},
  booktitle = {Advances in Neural Information Processing Systems},
  volume    = {35},
  pages     = {5982--5994},
  year      = {2022},
  doi       = {10.52202/068431-0433},
  url       = {https://proceedings.neurips.cc/paper_files/paper/2022/hash/27c546ab1e4f1d7d638e6a8dfbad9a07-Abstract-Conference.html}
}

@inproceedings{weihs2021rearrangement,
 title={Visual room rearrangement},
 author={Weihs, Luca and Deitke, Matt and Kembhavi, Aniruddha and Mottaghi, Roozbeh},
 booktitle={2021 IEEE/CVF Conference on Computer Vision and Pattern Recognition (CVPR)},
 pages={5918--5927},
 year={2021},
 organization={IEEE}
}

@misc{coumans2016pybullet,
 title={Pybullet, a python module for physics simulation for games, robotics and machine learning},
 author={Coumans, Erwin and Bai, Yunfei},
 year={2016}
}

@article{simeoni2025dinov3,
 title={Dinov3},
 author={Sim{\\'e}oni, Oriane and Vo, Huy V and Seitzer, Maximilian and Baldassarre, Federico and Oquab, Maxime and Jose, Cijo and Khalidov, Vasil and Szafraniec, Marc and Yi, Seungeun and Ramamonjisoa, Micha{\\"e}l and others},
 journal={arXiv preprint arXiv:2508.10104},
 year={2025}
}

@article{yang2024dav2,
 title={Depth anything v2},
 author={Yang, Lihe and Kang, Bingyi and Huang, Zilong and Zhao, Zhen and Xu, Xiaogang and Feng, Jiashi and Zhao, Hengshuang},
 journal={Advances in neural information processing systems},
 volume={37},
 pages={21875--21911},
 year={2024}
}

@article{khazatsky2024droid,
 title={Droid: A large-scale in-the-wild robot manipulation dataset},
 author={Khazatsky, Alexander and Pertsch, Karl and Nair, Suraj and Balakrishna, Ashwin and Dasari, Sudeep and Karamcheti, Siddharth and Nasiriany, Soroush and Srirama, Mohan Kumar and Chen, Lawrence Yunliang and Ellis, Kirsty and others},
 journal={arXiv preprint arXiv:2403.12945},
 year={2024}
}

@inproceedings{perrett2025hdepic,
 title={Hd-epic: A highly-detailed egocentric video dataset},
 author={Perrett, Toby and Darkhalil, Ahmad and Sinha, Saptarshi and Emara, Omar and Pollard, Sam and Parida, Kranti Kumar and Liu, Kaiting and Gatti, Prajwal and Bansal, Siddhant and Flanagan, Kevin and others},
 booktitle={2025 IEEE/CVF Conference on Computer Vision and Pattern Recognition (CVPR)},
 pages={23901--23913},
 year={2025},
 organization={IEEE}
}

@inproceedings{scenediff,
 title={SceneDiff: A benchmark and method for multiview object change detection},
 author={Wu, Yuqun and Lin, Chih-hao and Che, Henry and Tiwari, Aditi and Zou, Chuhang and Wang, Shenlong and Hoiem, Derek},
 booktitle={European Conference on Computer Vision},
 pages={637--656},
 year={2026},
 organization={Springer}
}

@inproceedings{alrasheed2026latent,
 title={Latent video prediction for world modeling: An evaluation uncovering intriguing favorable evidence},
 author={Alrasheed, Ali J and Parast, Aryan Yazdan and Azam, Basim and Bailey, James and Akhtar, Naveed},
 booktitle={The Fortieth Annual Conference on Neural Information Processing Systems Evaluations and Datasets Track},
 year={2026}
}

@inproceedings{sinha2026mapshift,
  title     = {{MapShift}: Controlled Post-Intervention Evaluation for Embodied World Models},
  author    = {Sinha, Aarav},
  booktitle = {Advances in Neural Information Processing Systems, Evaluations and Datasets Track},
  year      = {2026}
}

@inproceedings{friedlander2026goldilocs,
 title={GOLDILOCS: General object-level detection and labeling of changes in scenes},
 author={Friedlander, Almog and Shamir, Ariel and Fried, Ohad},
 booktitle={International Conference on Learning Representations},
 year={2026}
}

@article{guo2018cosimnet,
  title={Learning to Measure Change: Fully Convolutional Siamese Metric Networks for Scene Change Detection},
  author={Guo, Enqiang and Fu, Xinsha and Zhu, Jiawei and Deng, Min and Liu, Yu and Zhu, Qing and Li, Haifeng},
  journal={arXiv preprint arXiv:1810.09111},
  year={2018}
}

@inproceedings{ramkumar2022dsp,
  title={Differencing based Self-supervised pretraining for Scene Change Detection},
  author={Ramkumar, Vijaya Raghavan T. and Arani, Elahe and Zonooz, Bahram},
  booktitle={Conference on Lifelong Learning Agents (CoLLAs)},
  series={PMLR},
  volume={199},
  year={2022}
}

@inproceedings{alpherts2025emplace,
  title={{EMPLACE}: Self-Supervised Urban Scene Change Detection},
  author={Alpherts, Tim and Ghebreab, Sennay and van Noord, Nanne},
  booktitle={AAAI Conference on Artificial Intelligence},
  year={2025}
}

@inproceedings{poudel2024recore,
  title={{ReCoRe}: Regularized Contrastive Representation Learning of World Model},
  author={Poudel, Rudra P. K. and Pandya, Harit and Liwicki, Stephan and Cipolla, Roberto},
  booktitle={IEEE/CVF Conference on Computer Vision and Pattern Recognition (CVPR)},
  pages={22904--22913},
  year={2024}
}

@inproceedings{alimisis2026cde,
  title={Learning Robust Intervention Representations with Delta Embeddings},
  author={Alimisis, Panagiotis and Diou, Christos},
  booktitle={International Conference on Learning Representations (ICLR)},
  year={2026}
}

@article{an2026acpc,
  title={Diagnosing {JEPA} World Models with Action-Conditioned Predictive Consistency},
  author={An, Guo and Wu, Zijing and Dong, Honghua and Yan, Yuhao and Gui, Zixuan and Chen, Haochong and Ruan, Shanzhao and Wang, Xiang and Ling, Yurong and Tian, Qi},
  journal={arXiv preprint arXiv:2608.12939},
  year={2026}
}

@inproceedings{efroni2022exbmdp,
  title     = {Provable {RL} with Exogenous Distractors via Multistep Inverse Dynamics},
  author    = {Efroni, Yonathan and Misra, Dipendra and Krishnamurthy, Akshay and Agarwal, Alekh and Langford, John},
  booktitle = {International Conference on Learning Representations},
  year      = {2022}
}

@article{lamb2023acstate,
  title   = {Guaranteed Discovery of Control-Endogenous Latent States with Multi-Step Inverse Models},
  author  = {Lamb, Alex and Islam, Riashat and Efroni, Yonathan and Didolkar, Aniket and Misra, Dipendra and Foster, Dylan and Molu, Lekan and Chari, Rajan and Krishnamurthy, Akshay and Langford, John},
  journal = {Transactions on Machine Learning Research},
  year    = {2023}
}

@inproceedings{wang2022denoised,
  title     = {Denoised {MDPs}: Learning World Models Better Than the World Itself},
  author    = {Wang, Tongzhou and Du, Simon S. and Torralba, Antonio and Isola, Phillip and Zhang, Amy and Tian, Yuandong},
  booktitle = {International Conference on Machine Learning},
  year      = {2022}
}

@inproceedings{burda2019curiosity,
  title     = {Large-Scale Study of Curiosity-Driven Learning},
  author    = {Burda, Yuri and Edwards, Harri and Pathak, Deepak and Storkey, Amos and Darrell, Trevor and Efros, Alexei A.},
  booktitle = {International Conference on Learning Representations},
  year      = {2019}
}

@inproceedings{liu2024groundingdino,
  title={Grounding {DINO}: Marrying {DINO} with Grounded Pre-Training for Open-Set Object Detection},
  author={Liu, Shilong and Zeng, Zhaoyang and Ren, Tianhe and Li, Feng and Zhang, Hao and Yang, Jie and Jiang, Qing and Li, Chunyuan and Yang, Jianwei and Su, Hang and Zhu, Jun and Zhang, Lei},
  booktitle={European Conference on Computer Vision (ECCV)},
  year={2024}
}

@inproceedings{kirillov2023sam,
  title={Segment Anything},
  author={Kirillov, Alexander and Mintun, Eric and Ravi, Nikhila and Mao, Hanzi and Rolland, Chloe and Gustafson, Laura and Xiao, Tete and Whitehead, Spencer and Berg, Alexander C. and Lo, Wan-Yen and Doll{\'a}r, Piotr and Girshick, Ross},
  booktitle={IEEE/CVF International Conference on Computer Vision (ICCV)},
  year={2023}
}

\appendix
\section{Proposition 1: assumptions and proof}
\label{app:theory}

\textbf{Model.} Observations $x = Ms + \varepsilon\in\mathbb{R}^d$ with latent state $s=(w,n,e)$, world $w\in\mathbb{R}^{k}$, nuisance $n\in\mathbb{R}^{m}$ and ego state $e$, mixing $M=[M_w\;M_n\;M_e]$ of full column rank, and noise $\varepsilon\sim\mathcal{N}(0,\sigma^2 I)$. Because $M$ has full column rank it has a left inverse $M^{+}$ with $M^{+}M=I$; we write $S_{w,i}$ and $S_{n,j}$ for the rows of $M^{+}$ that return $w_i$ and $n_j$, so that $S_{n,j}M_w=0$, $S_{n,j}M_e=0$ and $S_{n,j}M_n=\iota_j^{\top}$, where $\iota_j$ is the $j$-th unit vector, and likewise for $S_{w,i}$. A step applies the action $a$ to $e$ and changes $(w,n)$ by $(\delta w,\delta n)$, independent of $a$ and of $s$. The encoder is linear, $E(x)=Fx$, and the predictor is exact when nothing but the ego state changes, so that the residual of a transition is $r=F(M_w\delta w+M_n\delta n)+F(\varepsilon_{t+1}-\varepsilon_t)$. The agent's own changes move the coordinates in $R\subseteq\mathbb{R}^k$ ($\dim R=r$), and nuisance pairs re-draw the coordinates in $C\subseteq\mathbb{R}^m$ ($\dim C=c$); the jumps have a covariance that is positive definite on $R$ and on $C$.

\textbf{Contrast terms.} The pull term is $\mathbb{E}\|FM_n\delta n\|^2$ over nuisance pairs; it is zero if and only if $FM_nv=0$ for all $v\in C$. The push term asks that a self-caused pair be separated by a margin; we idealise the hinge $\big(1-\|F(x_j-x_i)\|\big)_+$ of the method as the per-unit margin $\|FM_wu\|\ge\gamma\|u\|$ for all $u\in R$. An encoder \emph{satisfies both terms} if it meets both conditions. Such encoders exist for every $r$ and $c$: $F=\gamma\,[S_{w,1};\dots;S_{w,k}]$ maps $x$ to $\gamma w$ plus noise.

\textbf{Proof of (a).} Take two data models that differ only in which of two columns of $M$ is called world and which nuisance: in model~1 the column $M_{w,i}$ carries the world coordinate $w_i$ and $M_{n,j}$ the nuisance coordinate $n_j$; in model~2 the same two columns carry $n_j$ and $w_i$. If $w_i$ and $n_j$ have the same distribution of states and jumps and are independent of the rest of $s$, the two models generate the same joint distribution of $(x_t,a_t,x_{t+1})$. A learner that sees only these transitions therefore produces a score $\rho(x_t,a_t,x_{t+1})$ with the same distribution in both models. A change of $w_i$ in model~1 is a change of $n_j$ in model~2 and the reverse, so $\Pr_1[\rho_{\text{world}}>\rho_{\text{nuis}}]=\Pr_2[\rho_{\text{nuis}}>\rho_{\text{world}}]$, and with ties counted as one half $\mathrm{AUC}_1+\mathrm{AUC}_2=1$. One of the two is at most $1/2$. The argument holds for any learner, linear or not, and for action-conditioned as well as action-free predictors, because the action carries no information about $(\delta w,\delta n)$. The simulation is built so that world and nuisance coordinates have identical statistics, and prediction-only training indeed gives 0.495 (action-free) and 0.505 (action-conditioned).

\textbf{Proof of (b).} Let $F$ satisfy both terms. For a pushed world change $\delta w\in R$ the noiseless residual has $\|r\|=\|FM_w\delta w\|\ge\gamma\|\delta w\|>0$, and for a covered nuisance change $\delta n\in C$ it has $\|r\|=\|FM_n\delta n\|=0$. Every pushed world change therefore scores above every covered nuisance change, so the AUC is 1. With noise, $r$ gains the term $F(\varepsilon_{t+1}-\varepsilon_t)$, whose size is proportional to $\sigma$, and the AUC tends to 1 as $\sigma\to0$. If $c=m$ then $FM_n=0$ and $Fx=FM_ww+FM_ee+F\varepsilon$, so the code does not depend on $n$. If also $r=k$, then $\|FM_wu\|\ge\gamma\|u\|$ for every $u$, so $FM_w$ is injective and a world change always moves the code. This is the paired-view argument of \citet{vonkugelgen2021content} written for the residual.

\textbf{Proof of (c).} Let $F_0$ satisfy both terms, and write $S_n$ and $S_w$ for the blocks of rows of $M^{+}$ that return $n$ and $w$, so that $S_nM_n=I$, $S_nM_w=0$, $S_wM_w=I$ and $S_wM_n=0$. $R$ and $C$ are arbitrary subspaces; nothing below assumes they are aligned with coordinates. \emph{Uncovered nuisance.} Take a unit direction $u_0\notin C$ and a linear functional $\phi$ on $\mathbb{R}^m$ with $\phi(C)=0$ and $\phi(u_0)=1$. For a unit vector $v$ and $\beta>0$ set $F=F_0+\beta\,v\,\phi^{\top}S_n$. Then $FM_w=F_0M_w$ and $FM_nu=F_0M_nu$ for $u\in C$, so $F$ still satisfies both terms, while $\|FM_nu_0\|\ge\beta-\|F_0M_nu_0\|$ can be made larger than the response to any world change of bounded size. Without noise, and for world changes of size at most a fixed bound, a unit nuisance change along $u_0$ then outranks every such world change, so the AUC for this pair class is 0. \emph{Unpushed world.} Take a unit direction $u_1\notin R$ and a linear functional $\psi$ on $\mathbb{R}^k$ with $\psi(R)=0$ and $\psi(u_1)=1$, and set $F=F_0-(F_0M_wu_1)\,\psi^{\top}S_w$. Then $FM_wu_1=0$, $FM_wu=F_0M_wu$ for $u\in R$ and $FM_n=F_0M_n$, so $F$ satisfies both terms and does not respond to world changes along $u_1$. The contrast terms alone therefore say nothing about directions they do not cover. $\square$

\textbf{What the proposition does not say.} Part (a) assumes that the two factors are indistinguishable in the observed transitions, including how they respond to actions. If world and nuisance have different temporal or action-conditioned statistics, prediction may discover the distinction. Part (b) is a sufficient condition in the idealised model, with a linear encoder, an exact ego-motion predictor and a norm margin. It is not a guarantee for the implemented loss, which uses cosine distance and noisy pixel-difference masks; a norm margin can register a change of magnitude that cosine distance ignores. It gives sufficient conditions and says which conclusions need coverage; it does not say how gradient training chooses among the encoders that satisfy both terms. In the simulation, the variance term and the small code ($8$ dimensions for $4$ ego and $4$ world coordinates) select encoders far from the adversarial ones of part (c). Uncovered nuisance directions remain confounded (AUC 0.52--0.71) but are not inverted. Unpushed world directions are still detected (0.91--0.96). With every nuisance direction covered, even $r=0$ separates (0.959). Appendix~\ref{app:sweep} tests each part.

\textbf{Simulation.} Linear-Gaussian data as above (12 latent dimensions, a random orthogonal $M$, an 8-dimensional code; the released script gives every setting), five seeds; world-vs-nuisance AUC of $\|r\|$ on held-out changes of equal energy. Prediction-only (action-conditioned or action-free): 0.50. With both contrast terms and full coverage: 0.966, world-state $R^2$ 0.997. Half of the nuisance directions covered: both terms 0.83, no push 0.74, no nuisance pairs 0.70; none covered: no-push variant 0.50.

\section{Additional results and details}

\begin{table}[h]
\begin{minipage}[t]{0.50\linewidth}
\centering\small\setlength{\tabcolsep}{3.5pt}
\caption{\textbf{What the second loss costs}, held-out houses, three seeds. Prediction error: per-patch $1-\cos$ between the two-step prediction and the actual view, on revisits where nothing changed; each model is measured in its own embedding space. Weight 1 was not tuned.}
\label{tab:weights}
\begin{tabular}{@{}lccc@{}}
\toprule
Weight of & same & & prediction \\
$\mathcal{L}_{\text{IC}}$ & pose $\uparrow$ & revisit $\uparrow$ & error $\downarrow$ \\
\midrule
0 (base) & 0.800 & 0.537 & \textbf{0.031} \\
0.3 & \textbf{0.968} & \textbf{0.784} & 0.075 \\
1 (ours) & 0.956 & 0.769 & 0.068 \\
3 & 0.953 & 0.752 & 0.076 \\
\bottomrule
\end{tabular}
\end{minipage}\hfill
\begin{minipage}[t]{0.46\linewidth}
\centering\small\setlength{\tabcolsep}{3pt}
\caption{\textbf{False alarms on revisits}, held-out houses (\%), at the threshold that finds 80\% of the real changes. 95\% house-bootstrap intervals; bold: fewest.}
\label{tab:alarms}
\begin{tabular}{@{}lcc@{}}
\toprule
& nothing & only the light \\
Model & changed $\downarrow$ & changed $\downarrow$ \\
\midrule
DINOv3 & 79.0 {\scriptsize[68.9, 84.2]} & 79.9 {\scriptsize[69.9, 84.0]} \\
base & 72.6 {\scriptsize[67.9, 77.5]} & 73.9 {\scriptsize[69.0, 78.8]} \\
IC & \textbf{43.5} {\scriptsize[35.6, 53.2]} & \textbf{44.0} {\scriptsize[35.4, 53.6]} \\
\bottomrule
\end{tabular}
\end{minipage}
\end{table}
\label{app:extra}

\textbf{Implementation details.} DINOv3 ViT-S/16 gives a $16{\times}16$ token grid on a $256$-pixel frame; we average-pool it $2{\times}2$ to the $8{\times}8$ grid used everywhere, and pixel-difference masks are pooled over the same $32{\times}32$-pixel cells. The variance term of Eq.~(1) is computed per feature dimension over all tokens of the online encoder in the batch ($64$ frames $\times$ $64$ cells), after centring. Targets come from the EMA encoder with stop-gradient. Each step draws $64$ stream transitions for $\mathcal{L}_{\text{JEPA}}$ and $32$ self-caused pairs for $\mathcal{L}_{\text{IC}}$. In Eq.~(2) the push and pull sums are divided by $\max(|R|,1)$ and $\max(|U|,1)$, so a pair with an empty pseudo-mask (0.3\% of pairs) contributes only to the pull terms. The IC-only control sets the weight of the prediction term to zero and keeps everything else, including the variance term and the batch composition; its predictor then receives no gradient and is not used for scoring. The predictor-free (encoder-only) readout compares cells at the same image position, $r_c=1-\cos(E(A)_c,E(B)_c)$, and scores a pair by $\max_c r_c$.

\textbf{Controls on the original revisit test} (house bootstrap). IC with an action-free predictor scores 0.725 (IC $-$ it: $+0.045$~[0.023, 0.068]$^*$; encoder-only readouts $+0.015$~[$-0.002$, 0.032]). IC read without its predictor scores 0.735; IC trained without the prediction loss scores 0.724 with the same readout (IC with its predictor $-$ it: $+0.046$~[0.017, 0.077]$^*$). Without the 563 lamp pairs IC scores 0.770 ($+0.000$~[$-0.012$, 0.013]; change vs.\ lighting $+0.002$~[$-0.010$, 0.014]). With every view A replaced by that of another pair (one fixed permutation), IC scores 0.714 and base 0.537 (IC original $-$ shuffled: $+0.055$~[0.032, 0.080]$^*$). By change kind, the shuffle lowers opens (0.835 to 0.756) and switch-ons (0.863 to 0.776) but not moves (0.747 to 0.748); closes and switch-offs are only 7 pairs each. This is why Table~\ref{tab:balanced} is the revisit test that requires memory.

\textbf{Mixed-simulator control.} A prediction-only model trained on THOR and PyBullet together reaches 0.122 (PyBullet), 0.716 (THOR) and 0.772 (RoomR) on the same-pose tests, and 0.525 on THOR revisits. IC trained on the same data reaches 0.860, 0.970, 0.970 and 0.753. Only on PyBullet revisits is IC slightly worse ($-0.02^*$).

\textbf{Supervised change head} (planned). Same model, data, predictor and steps as IC. The three IC terms are replaced by a two-layer head on $[u, v, |u-v|]$ of unit-normalised cells. The head is trained with binary cross-entropy on the IC mask, averaged separately over changed and unchanged cells, and on jitter copies labelled unchanged. On the original revisit test it scores 0.722 (residual) and 0.716 (head) against 0.769 for IC; on same-pose pairs 0.962 (encoder distance) and 0.974 (head).

\begin{figure}[!htbp]
\centering
\includegraphics[width=0.82\linewidth]{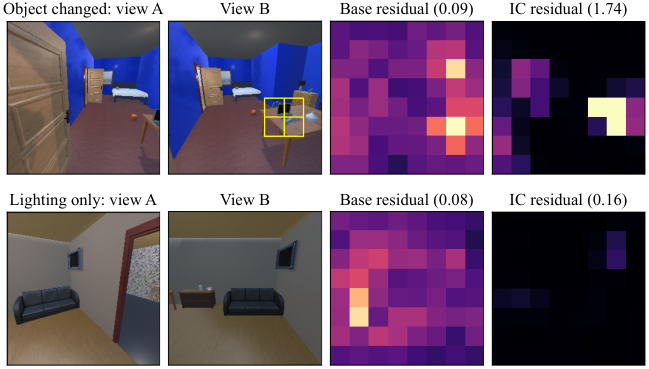}
\caption{\textbf{Per-patch revisit residuals} (seed 0, each model's own predictor) for one changed-object pair and one lighting-only pair, both drawn at random from the held-out houses by a rule fixed before drawing. Yellow boxes: changed cells. Each map is scaled by that model's 99th-percentile residual. The base model's residual is spread over the image in both pairs; IC's peaks on the moved object and stays near zero under the lighting change.}
\label{fig:resid}
\end{figure}

\begin{table}[!htbp]
\centering\small
\caption{\textbf{V-JEPA~2 surprise}, AUC of real change vs.\ lighting change. Below 0.5: a lighting change is more surprising than a moved object.}
\label{tab:vjepa}
\begin{tabular}{lcc}
\toprule
Pairs & same pose & after a $30^\circ$ turn \\
\midrule
Simulated houses (held out) & 0.78 & 0.40 \\
Unseen iTHOR rooms (RoomR) & 0.66 & 0.39 \\
\bottomrule
\end{tabular}
\end{table}

\begin{table}[!htbp]
\centering\small
\caption{\textbf{Kill tests and ablations}, held-out houses, AUC, mean of three seeds.}
\label{tab:kill}
\begin{tabular}{@{}lcc@{}}
\toprule
Variant & same pose & revisit \\
\midrule
\rowcolor{icrow}\textbf{Interaction contrast} & \textbf{0.956} & \textbf{0.769} \\
\quad no nuisance (jitter) term & 0.953 & 0.752 \\
\quad push only (no pull on unchanged cells) & 0.944 & 0.644 \\
\quad temporal pairs (consecutive frames instead of self-caused pairs) & 0.873 & 0.584 \\
\quad no push term & 0.562 & 0.473 \\
\quad random cells (same number of cells, wrong place) & 0.558 & 0.411 \\
\midrule
base (no IC), reference & 0.800 & 0.537 \\
\bottomrule
\end{tabular}
\end{table}

\textbf{First-view checks on the balanced test} (planned, same 806 pairs, no training). \emph{Shuffled B:} each pair keeps its view A and actions, and its view B is replaced by the B of another pair (fixed permutation). IC 0.472~[0.430, 0.513], base 0.489~[0.458, 0.520]; IC original minus shuffled $+0.163$~[0.113, 0.214]$^*$. \emph{First-view probe:} mean-pooled encoder tokens of view A only, standardised logistic regression ($C{=}1$), five-fold cross-validation grouped by house, out-of-fold AUC: IC encoder 0.605~[0.582, 0.636], base encoder 0.542~[0.533, 0.556]. \emph{Encoder size:} IC 0.635 (ViT-S), 0.666 (ViT-B), 0.672 (ViT-L); base 0.519, 0.511, 0.507; IC $-$ base $+0.155$~[0.126, 0.188]$^*$ (ViT-B) and $+0.164$~[0.137, 0.196]$^*$ (ViT-L). \emph{Interaction:} (IC $-$ IC with an action-free predictor) $-$ (base $-$ action-free) $= +0.111$~[0.087, 0.138]$^*$. \emph{By change kind} (change pairs of each kind against their own matched controls), IC vs.\ base: opened 0.683 vs.\ 0.518 ($+0.165^*$, 152 pairs), switched on 0.738 vs.\ 0.508 ($+0.230^*$, 80), moved 0.582 vs.\ 0.525 ($+0.057^*$, 72), removed 0.538 vs.\ 0.526 ($+0.011$, n.s., 85); closed and switched off have 7 pairs each and are not scored.

\textbf{Memory question answering} (planned). One question per visit from simulator metadata (open? on? still here? where it was?); memory holds the state at A, re-inspection gives the state at B. Per-house budget, places ranked by each model's score. Balanced set, budgets 10\%, 25\%, 50\%: IC 0.614, 0.695, 0.811; supervised head 0.607, 0.683, 0.798; base 0.574, 0.645, 0.756; DINOv3 0.576, 0.643, 0.763; random 0.572, 0.640, 0.750; oracle 0.644, 0.779, 1.000. With the 800 lighting visits added (25\% budget): IC 0.864, base, DINOv3 and random 0.815, oracle 0.965. IC $-$ DINOv3 at 25\% on the balanced set: $+0.053$~[0.038, 0.068]$^*$; IC $-$ supervised head $+0.012$~[$-0.001$, 0.026].

\textbf{Closed-loop patrol} (planned, one addendum before scoring). In each of the 151 validation houses, the generator looks for six places with up to six tracked objects visible in both views. A place is a route pose A and the pose B reached by the robot's turn and step, at least 1\,m apart. Houses with at least four places are kept: 101 houses, of which 65 have six places, 17 five and 19 four. The addendum widened this search, before any scoring, after only 20 of the first 100 houses had six places. The world is never reset. Before each of five rounds, each place has one visible change with probability 0.3, and the house lighting is randomised with probability 0.5. This gives 621 visible changes; 71 invisible ones remove their object from the questions. Each round, the robot sees every view B and re-inspects a share of the places; a re-inspected place's memory becomes the current view A and its true state. The robot then answers 11.2 questions per round on average from memory.

Patrol accuracy, re-inspecting 1/6, 1/3 or 1/2 of the places: IC 0.781, 0.837, 0.889; supervised head 0.782, 0.835, 0.893; base 0.760, 0.813, 0.876; DINOv3 0.756, 0.805, 0.858; IC with an action-free predictor 0.756, 0.807, 0.862; random 0.786, 0.852, 0.914; longest-ago first 0.794, 0.883, 0.933; oracle 0.925, 0.980, 0.997; no re-inspection 0.685. At a third: IC $-$ base $+0.024$~[0.004, 0.046]$^*$, IC $-$ DINOv3 $+0.032$~[0.013, 0.051]$^*$, IC $-$ longest-ago $-0.046$~[$-0.062$, $-0.030$]$^*$, IC $-$ random $-0.015$~[$-0.031$, 0.004]. Exploratory diagnosis (after the result): IC's score separates places with stale answers from the rest with AUC 0.58 (base 0.46, DINOv3 0.45), and greedy ranking leaves 36\% of places never re-inspected (base 57\%). Exploratory follow-up on the same episodes: ranking places by the sum of the residual's rank and the rank of time since the last re-inspection gives IC 0.881 at a third (IC $-$ longest-ago $-0.002$~[$-0.012$, 0.007]), base 0.881 and supervised head 0.882; subtracting each place's residual at its last re-inspection gives IC 0.832 and base 0.838.

\textbf{Ablation intervals} (Table~\ref{tab:kill}, house bootstrap). Random cells vs.\ base: $-0.241^*$ same pose. Temporal pairs short of IC: $+0.084$~[0.060, 0.105]$^*$ same pose, $+0.185$~[0.134, 0.235]$^*$ revisit. Push term (IC minus no push): $+0.394$~[0.360, 0.427]$^*$ same pose, $+0.296$~[0.254, 0.340]$^*$ revisit. Jitter term (IC minus no jitter): $+0.004$~[$-0.002$, 0.009] same pose, $+0.017$~[0.001, 0.033]$^*$ revisit.

\textbf{Seeds.} Table~\ref{tab:main} per-seed same-pose AUC: IC 0.957/0.953/0.959; base 0.811/0.792/0.796; AVL 0.848/0.856/0.846; frozen encoder 0.804/0.813/0.803; DWM 0.775/0.787/0.779; MotionJEPA 0.644/0.690/0.646; full labels 0.809/0.798/0.796; action-free 0.473/0.493/0.501. Revisit: IC 0.785/0.758/0.766; base 0.514/0.542/0.556; AVL 0.542/0.545/0.546; frozen encoder 0.490/0.513/0.492; DWM 0.519/0.541/0.562; MotionJEPA 0.427/0.442/0.434; full labels 0.529/0.539/0.557; action-free 0.410/0.429/0.412.

\textbf{MotionJEPA weights.} Five settings of the invariance/variance weights (0.5/1.0 as used, 2/0.25, 2/1, 1/1, 0.5/0.25). Best same pose 0.691, best revisit 0.466; every setting is below base (0.800/0.537).

\textbf{What the pseudo-masks mark.} We compared the cells marked by the training rule (pixel difference above 20, more than 3\% of a cell) with the simulator's area of the changed object, over all 14,998 self-caused training pairs; simulator masks are used only for this audit, never for training. The pseudo-mask is empty in 0.3\% of pairs, and marks more than four times the object's area plus one cell in 5.6\%. Over-marking is concentrated in lamp switches (light on/off, 563 pairs), where 67--72\% of pairs mark more than that because the light spills onto the room; this spill is a physical result of the action, but it is not the object. Moves come next (22\%), since a moved object changes two places and casts new shadows. For opening and closing (75\% of pairs) over-marking is below 1\%. The audit script and its output are part of the released code.

\textbf{Sensitivity.} Push margin 0.3/0.5/0.7 and pixel threshold 10/20/40 (seed 0): same-pose AUC 0.928--0.964.

\textbf{Amount of world change in the stream (dose).} The fraction of steps in which an external object change occurs in the training stream is set to 0\%, 10\%, 30\% or 50\% (three seeds each, same 12k-step schedule). For the action-conditioned model, more external change hurts same-pose detection (base: 0.856, 0.837, 0.800, 0.755 at 0/10/30/50\%; 50\% vs 0\%: $-0.101$~[$-0.121$, $-0.080$]$^*$), as expected if unexplained world change is absorbed as noise. IC is stable once changes are present (same pose 0.928, 0.956, 0.957; Table~\ref{tab:dose}); its revisit lead over base is $+0.206^*$, $+0.232^*$ and $+0.223^*$ at 10/30/50\%.

\begin{table}[h]
\centering\small
\caption{\textbf{Dose study}, held-out houses, AUC (three seeds). Rows: fraction of training steps with an external world change; IC was not trained at 0\%.}
\label{tab:dose}
\begin{tabular}{@{}lcccc@{}}
\toprule
& \multicolumn{2}{c}{same pose} & \multicolumn{2}{c}{revisit} \\
External change & base & IC & base & IC \\
\midrule
0\% & 0.856 & not run & 0.546 & not run \\
10\% & 0.837 & 0.928 & 0.543 & 0.749 \\
30\% & 0.800 & 0.956 & 0.537 & 0.769 \\
50\% & 0.755 & 0.957 & 0.528 & 0.751 \\
\bottomrule
\end{tabular}
\end{table}

\textbf{Walkthrough adaptation does not fix unseen rooms (negative).} Before adding 3D geometry, we tried adapting the predictor on a walkthrough (encoder frozen, 1,000 steps). The walkthrough covered either the RoomR rooms themselves (same rooms, goal state) or other iTHOR rooms. Revisit AUC stays at or below chance for every model (IC 0.44, base 0.52, action-free 0.51; three seeds, both walkthroughs). This is why Section~\ref{sec:real} uses a training-free 3D warp.

\textbf{Counterfactual residual transport (pilot, negative).} Counterfactual world models transport the factual residual onto the prediction for another action~\citep{balestriero2026cfwm}. We planned a two-stage test on PyBullet: a 100-scene pilot, then 400 new scenes. Naive patch-aligned transport should help for global nuisance and fail for local change. Transporting the local part through 3D correspondence should be best overall. In the pilot the combined transport was not the lowest-error variant for either model, a kill condition fixed in advance, so stage 2 was not run and nothing is claimed.

\textbf{CYWS-3D comparison.} Same-pose test (1,647 pairs; viewpoint pairs excluded), house-clustered bootstrap with 2,000 resamples (generator seed fixed in the script before scoring). CYWS-3D 0.944; IC 0.957/0.953/0.959; raw DINOv3 maximum patch distance 0.897. IC $-$ CYWS-3D $+0.013$~[$-0.007$, 0.033]; DINOv3 $-$ CYWS-3D $-0.047$~[$-0.069$, $-0.025$]$^*$; IC $-$ DINOv3 $+0.060$~[0.037, 0.084]$^*$. Revisits use the 2,001 validation pairs of Table~\ref{tab:main}. CYWS-3D runs its released 3D registration (ZoeD\_NK depth, SuperGlue indoor matches, RANSAC), and the pair score is the maximum of its two centre heatmaps. Registration found too few matches on 19 pairs, which are scored with identity registration. CYWS-3D 0.694 (change vs lighting 0.686); with identity registration on every pair 0.576. IC $-$ CYWS-3D $+0.075$~[0.020, 0.128]$^*$ (change vs lighting $+0.083$~[0.025, 0.137]$^*$), house bootstrap over the 100 houses with IC seeds averaged inside each resample. Matching ran on the GPU and depth was precomputed; the scoring rule was fixed in advance.

\textbf{IC without prediction loss on real data} (planned addendum to the IC-only control). Same zero-shot real readout; both models rescored in one run (IC reproduces the paper's 0.728 and 0.661). Cell AUC, IC without prediction loss / IC / DINOv3: SceneDiff kitchens 0.694 / 0.728 / 0.553 (difference $-0.034$~[$-0.047$, $-0.014]^*$, three-home bootstrap); SceneDiff varied 0.645 / 0.661 / 0.701 ($-0.016$~[$-0.030$, $-0.003$]$^*$, pairs); RC-3D 0.580 / 0.596 / 0.648 ($-0.016$~[$-0.027$, $-0.005$]$^*$, pairs). As the plan specified, we did not run 3RScan (its rows use a different training recipe) or ChangeSim (its scoring script takes only the original checkpoints).

\textbf{3D warp details.} Depth: Depth Anything V2 metric-indoor-small on simulator frames (camera tilt recovered photometrically per pair and equal to the generator's), ground-truth depth and pose on 3RScan. About half of the $8{\times}8$ cells are visible in both views. The warp lowers DINOv3's no-change residual floor from 0.39 to 0.18. Warping the token head instead of the backbone hurts models whose head carries absolute position; we therefore warp backbone tokens for every model.

\textbf{Real-data score.} For SceneDiff, RC-3D and DROID-trained models, a fixed score per cell: one minus the largest cosine similarity to any cell of the other view; pair score is the maximum over cells. Ground-truth masks are downsampled to the $8{\times}8$ grid at $\geq3\%$ coverage.

\section{Coverage sweep in the linear model}
\label{app:sweep}

We vary how many of the four world directions the robot's own changes move ($r$) and how many of the four nuisance directions the pairs cover ($c$). The predictions and the threshold were fixed before the 25 runs. All of them held (Tables~\ref{tab:ident_sweep} and~\ref{tab:ident_checks}).

\begin{table}[!htbp]
\centering\small
\caption{\textbf{Identifiability sweep} (linear-Gaussian toy), world-vs-nuisance AUC of $\|r\|$ for IC, mean of five seeds. Rows: world directions the agent's own changes move ($r$ of 4); columns: nuisance directions covered by nuisance pairs ($c$ of 4). Prediction-only training: 0.495 (action-free), 0.505 (action-conditioned). Proposition~\ref{prop:main} guarantees separation of all world from all nuisance changes only at $r{=}4$, $c{=}4$. Bold: best per row.}
\label{tab:ident_sweep}
\begin{tabular}{@{}lccccc@{}}
\toprule
rank $r$ & $c{=}0$ $\uparrow$ & $c{=}1$ $\uparrow$ & $c{=}2$ $\uparrow$ & $c{=}3$ $\uparrow$ & $c{=}4$ $\uparrow$ \\
\midrule
4 & 0.703 & 0.773 & 0.828 & 0.901 & \textbf{0.966} \\
3 & 0.668 & 0.746 & 0.808 & 0.886 & \textbf{0.960} \\
2 & 0.627 & 0.717 & 0.787 & 0.878 & \textbf{0.955} \\
1 & 0.570 & 0.673 & 0.763 & 0.852 & \textbf{0.945} \\
0 & 0.505 & 0.632 & 0.740 & 0.846 & \textbf{0.959} \\
\bottomrule
\end{tabular}
\end{table}

\begin{table}[!htbp]
\centering\small
\caption{\textbf{Empirical behaviour under partial coverage} (linear-Gaussian toy, five seeds), each a yes/no question, its answer and the evidence; predictions and the threshold $\tau=0.90$ were hashed before the sweep. Rows 1--3 test consequences of Proposition~\ref{prop:main}; rows 4--5 test how gradient training behaves where the proposition guarantees nothing. Bold: a Yes.}
\label{tab:ident_checks}
\begin{tabular}{@{}p{0.52\linewidth}cp{0.32\linewidth}@{}}
\toprule
Check & Answer & Evidence \\
\midrule
Is AUC at least $\tau$ at $r{=}4$, $c{=}4$? & \textbf{Yes} & 0.966 (sd 0.003) \\
Are covered nuisance directions separated (all $r,c\ge1$)? & \textbf{Yes} & pushed world vs covered nuisance 0.964--0.979 in all 16 cells \\
Do uncovered nuisance directions remain confounded when $c<4$? & \textbf{Yes} & world vs uncovered nuisance 0.52--0.71, below $\tau$ and below the covered AUC in every cell \\
Are unpushed world directions still detected when $r<4$? & \textbf{Yes} & unpushed vs none 0.907--0.960 (pushed vs none 0.964--0.979); not guaranteed by the proposition \\
Does AUC rise with coverage at every rank? & \textbf{Yes} & 5 rows of Table~\ref{tab:ident_sweep} \\
\bottomrule
\end{tabular}
\end{table}

\begin{table}[h]
\centering\small
\caption{\textbf{Evaluation ladder}, from the training distribution to real robot video. None of these scenes is used for training.}
\label{tab:ladder}
\begin{tabular}{@{}p{2.1cm}p{4.3cm}rp{5.2cm}@{}}
\toprule
Test & Source & Pairs & What differs between the views \\
\midrule
THOR same pose & held-out ProcTHOR houses & 1,647 & real change vs.\ lighting; no camera motion \\
THOR revisit & held-out ProcTHOR houses & 2,001 & $30^\circ$ turn + 0.25\,m; 800 none / 800 lighting / 401 external change \\
RoomR revisit & unseen iTHOR rooms~\citep{weihs2021rearrangement} & 2,367 & as above, rearrangement changes \\
ChangeSim & Unreal warehouses~\citep{park2021changesim} & 1,662 & real changes; normal light, darkness, dust \\
SceneDiff & real videos~\citep{scenediff}; kitchen subset from HD-EPIC~\citep{perrett2025hdepic} & 250 & changes made by people; viewpoint varies \\
3RScan & real indoor rescans~\citep{wald2019rio} & 1,384 & object changes vs.\ none; natural exposure \\
\bottomrule
\end{tabular}
\end{table}

\section{Real scenes in detail}

\begin{table}[!htbp]
\centering\small
\caption{\textbf{Break tests on the kitchen result} (planned), IC $-$ DINOv3 cell AUC, pair bootstrap.}
\label{tab:kitchen}
\begin{tabular}{@{}lcc@{}}
\toprule
Test & pairs & IC $-$ DINOv3 \\
\midrule
pooled (as reported) & 100 & $+0.174$ [0.134, 0.216]$^*$ \\
mean within-pair AUC & 100 & $+0.181$ [0.148, 0.213]$^*$ \\
hand/arm cells removed & 100 & $+0.176$ [0.134, 0.219]$^*$ \\
small / large changed objects & 52 / 48 & $+0.206^*$ / $+0.158^*$ \\
sharp / blurry frames & 50 / 50 & $+0.216^*$ / $+0.134^*$ \\
\bottomrule
\end{tabular}
\end{table}

\begin{table}[!htbp]
\centering\small
\caption{\textbf{Revisits with 3D warp} (backbone tokens), change vs.\ no change AUC, three seeds. ``low LR'': backbone learning rate $\times0.1$.}
\label{tab:warp}
\begin{tabular}{@{}lcc@{}}
\toprule
Model & RoomR (unseen rooms) & 3RScan (real) \\
\midrule
DINOv3 (no training) & 0.616 & 0.764 \\
IC, mixed training & 0.661 & 0.739 \\
IC, mixed, low LR & \textbf{0.673} & \textbf{0.773} \\
base, low LR & 0.600 & 0.753 \\
AVL, low LR & 0.586 & 0.740 \\
\bottomrule
\end{tabular}
\end{table}

\label{app:real}

Table~\ref{tab:bench_ci} gives an interval for every test set, Table~\ref{tab:split_home} splits the real pairs by home and camera, Table~\ref{tab:object} scores single objects, Table~\ref{tab:size} repeats the study with larger encoders, and Table~\ref{tab:more_homes} adds homes that no earlier analysis used.

\begin{table}[!htbp]
\centering\small
\caption{\textbf{Benchmark with per-domain intervals}: AUC (first line) and 95\% bootstrap interval (second line; bootstrap unit after the pair count; three seeds averaged inside each resample). RoomR and 3RScan rows use the models trained on both simulators with a lower backbone learning rate (Table~\ref{tab:warp}). Bold: best point estimate per row.}
\label{tab:bench_ci}
\begin{tabular}{@{}lccc@{}}
\toprule
Test set (pairs; unit) & DINOv3 $\uparrow$ & base $\uparrow$ & IC $\uparrow$ \\
\midrule
THOR same pose (1,647; house) & 0.897 & 0.800 & \textbf{0.956} \\
 & [0.872, 0.918] & [0.768, 0.827] & [0.943, 0.969] \\
THOR revisit (401 change vs.\ 800 no change; house) & 0.524 & 0.537 & \textbf{0.769} \\
 & [0.482, 0.567] & [0.504, 0.572] & [0.738, 0.800] \\
RoomR revisit, unseen (1,578 change/no-change; room) & 0.616 & 0.600 & \textbf{0.673} \\
 & [0.596, 0.637] & [0.579, 0.624] & [0.651, 0.696] \\
3RScan revisit, real (1,384; scene) & 0.764 & 0.753 & \textbf{0.773} \\
 & [0.688, 0.819] & [0.673, 0.809] & [0.696, 0.826] \\
ChangeSim, darkness (1,117 frames; sequence) & 0.257 & 0.237 & \textbf{0.539} \\
 & [0.184, 0.329] & [0.178, 0.306] & [0.508, 0.574] \\
SceneDiff kitchens, real (100; home, only 3) & 0.553 & 0.537 & \textbf{0.728} \\
 & [0.551, 0.568] & [0.510, 0.572] & [0.697, 0.764] \\
SceneDiff varied, real (150; pair) & \textbf{0.701} & 0.632 & 0.661 \\
 & [0.668, 0.733] & [0.609, 0.656] & [0.628, 0.695] \\
\bottomrule
\end{tabular}
\end{table}

\begin{table}[!htbp]
\centering\small\setlength{\tabcolsep}{4pt}
\caption{\textbf{Real-world result split by home and camera}: IC $-$ DINOv3 cell AUC with 95\% home-bootstrap interval; ``IC wins'': homes where IC beats DINOv3; ``leave-one-out'': range of the pooled difference when one home is left out. SD: SceneDiff. Varied rows: the participant (taken as the home) and the device of each video come from the dataset authors; the device rows bootstrap over pairs, since locations were not recorded. For 11 of the 150 pairs the raw metadata is missing; without them the participant row is $-0.048$ [$-0.109$, $-0.014$]$^*$. With six participants the home interval is approximate. ``IC wins'' counts units where both classes occur. Bold: largest difference per column.}
\label{tab:split_home}
\begin{tabular}{@{}lcccc@{}}
\toprule
Subset (camera) & homes / pairs & IC $-$ DINOv3 $\uparrow$ & IC wins $\uparrow$ & leave-one-out $\uparrow$ \\
\midrule
SD kitchens (egocentric) & 3 / 100 & \textbf{+0.174} [0.134, 0.196]$^*$ & \textbf{3 / 3} & \textbf{+0.161 to +0.187} \\
SD varied, by pair & 6 / 150 & $-0.040$ [$-0.082$, 0.005] & 69 / 140 & $-0.043$ to $-0.030$ \\
SD varied, by participant & 6 / 150 & $-0.040$ [$-0.082$, $-0.011$]$^*$ & 1 / 6 & $-0.054$ to $-0.027$ \\
\quad iPhone 15 & 1 / 42 & $-0.050$ [$-0.133$, 0.045] & 27 / 42 & $-0.070$ to $-0.032$ \\
\quad iPhone 14 Pro & 1 / 28 & $-0.001$ [$-0.073$, 0.066] & 11 / 27 & $-0.019$ to $+0.010$ \\
\quad iPad & 1 / 24 & $+0.040$ [$-0.046$, 0.133] & 13 / 23 & $+0.020$ to $+0.064$ \\
\quad iPhone 15 Pro & 1 / 17 & $+0.027$ [$-0.076$, 0.164] & 6 / 12 & $-0.007$ to $+0.089$ \\
\quad iPhone 12 & 1 / 14 & $+0.010$ [$-0.084$, 0.118] & 5 / 14 & $-0.024$ to $+0.042$ \\
\quad five other devices & 4 / 25 & $-0.150$ [$-0.229$, $-0.059$]$^*$ & 7 / 22 & $-0.161$ to $-0.118$ \\
3RScan rescans (RGB-D) & 46 / 1,384 & $+0.009$ [$-0.005$, 0.022] & 12 / 29 & $+0.004$ to $+0.012$ \\
\bottomrule
\end{tabular}
\end{table}

\begin{table}[!htbp]
\centering\small
\caption{\textbf{Object-level scores} on SceneDiff test from the released instance masks: object AUC = each annotated object's highest cell score (cells its mask covers at ${\ge}3\%$ in the sampled frames) vs all unchanged cells; three-seed mean; 95\% bootstrap over homes (kitchens) or pairs (varied). Added: only in capture 2; removed: only in capture 1; moved: in both. Eight kitchen pairs whose stored files kept fewer than six frames are excluded (mask rebuild agrees with stored change cells on 99.88\% of cells). Bold: best per row.}
\label{tab:object}
\begin{tabular}{@{}lcccc@{}}
\toprule
Change type (objects) & DINOv3 $\uparrow$ & base $\uparrow$ & IC $\uparrow$ & IC $-$ DINOv3 $\uparrow$ \\
\midrule
\multicolumn{5}{@{}l}{\emph{SD kitchens (3 homes, 92 pairs)}} \\
added (103) & 0.822 & 0.795 & \textbf{0.901} & +0.079 [0.046, 0.102]$^*$ \\
removed (97) & 0.735 & 0.727 & \textbf{0.900} & +0.165 [0.138, 0.179]$^*$ \\
moved (109) & 0.791 & 0.838 & \textbf{0.931} & +0.140 [0.097, 0.167]$^*$ \\
all (309) & 0.784 & 0.789 & \textbf{0.911} & +0.127 [0.087, 0.140]$^*$ \\
\midrule
\multicolumn{5}{@{}l}{\emph{SD varied (150 pairs)}} \\
added (72) & 0.909 & 0.878 & \textbf{0.933} & +0.025 [$-$0.015, 0.062] \\
removed (114) & 0.830 & 0.833 & \textbf{0.896} & +0.066 [0.021, 0.112]$^*$ \\
moved (177) & 0.899 & 0.915 & \textbf{0.941} & +0.042 [0.018, 0.066]$^*$ \\
all (363) & 0.879 & 0.882 & \textbf{0.925} & +0.046 [0.024, 0.068]$^*$ \\
\bottomrule
\end{tabular}
\end{table}

\begin{table}[!htbp]
\centering\small\setlength{\tabcolsep}{4pt}
\caption{\textbf{Encoder size}: AUC by DINOv3 size, same recipe (last two blocks trainable, 12k steps, three seeds); ViT-S rows as in Table~\ref{tab:bench_ci}. 3RScan is omitted: its row in Table~\ref{tab:bench_ci} uses a separate recipe (gentler backbone fine-tuning on mixed data) that we did not repeat at larger sizes. THOR: THOR revisit; CS dark: ChangeSim darkness; SD: SceneDiff kitchens / varied. Three-seed means; $^*$95\% bootstrap interval of IC $-$ DINOv3 excludes 0 (SceneDiff kitchens resample only three homes, so their intervals are narrow). Bold: best per column within each size.}
\label{tab:size}
\begin{tabular}{@{}llcccc@{}}
\toprule
Encoder & Model & THOR $\uparrow$ & CS dark $\uparrow$ & SD kit. $\uparrow$ & SD var. $\uparrow$ \\
\midrule
ViT-S/16 (21M) & DINOv3 & 0.524 & 0.257 & 0.553 & \textbf{0.701} \\
 & base & 0.537 & 0.237 & 0.537 & 0.632 \\
 & IC & \textbf{0.769} & \textbf{0.539} & \textbf{0.728} & 0.661 \\
\midrule
ViT-B/16 (86M) & DINOv3 & 0.542 & 0.394 & 0.578 & \textbf{0.703} \\
 & base & 0.527 & 0.238 & 0.480 & 0.604 \\
 & IC & \textbf{0.823} & \textbf{0.576} & \textbf{0.755} & 0.679 \\
 & IC $-$ DINOv3 & +0.281$^*$ & +0.182$^*$ & +0.177$^*$ & $-$0.023 \\
\midrule
ViT-L/16 (300M) & DINOv3 & 0.528 & 0.433 & 0.624 & \textbf{0.694} \\
 & base & 0.529 & 0.288 & 0.507 & 0.617 \\
 & IC & \textbf{0.833} & \textbf{0.611} & \textbf{0.731} & 0.646 \\
 & IC $-$ DINOv3 & +0.305$^*$ & +0.177$^*$ & +0.106$^*$ & $-$0.048 \\
\bottomrule
\end{tabular}
\end{table}

\begin{table}[!htbp]
\centering\small\setlength{\tabcolsep}{4pt}
\caption{\textbf{More real homes} (planned; none used before; SD: SceneDiff): cell AUC, three-seed mean, and IC $-$ DINOv3 with 95\% bootstrap interval. Units: SD pairs (the validation kitchens are one home, HD-EPIC P09, so no home bootstrap); PASLCD scenes. SD validation is rebuilt from the released \texttt{video*.mp4} (3 varied pairs lack them); the same rebuild of SD test gives kitchens +0.212 [0.156, 0.235]$^*$ (3 homes) and varied $-$0.051 [$-$0.092, $-$0.008]$^*$; the main text reports $+0.174$ and $-0.040$ from the original frames, so the rebuild changes the size of both gaps but not their sign. $^*$Interval excludes 0. Bold: best per row.}
\label{tab:more_homes}
\begin{tabular}{@{}lcccc@{}}
\toprule
Test set (homes / pairs) & DINOv3 $\uparrow$ & base $\uparrow$ & IC $\uparrow$ & IC $-$ DINOv3 $\uparrow$ \\
\midrule
SD validation, kitchens (1 new / 55) & 0.543 & 0.483 & \textbf{0.749} & +0.207 [0.148, 0.262]$^*$ \\
SD validation, varied (pair / 47) & \textbf{0.806} & 0.688 & 0.759 & $-$0.047 [$-$0.111, 0.015] \\
SD validation, all (102 pairs) & 0.686 & 0.607 & \textbf{0.727} & +0.041 [$-$0.011, 0.097] \\
PASLCD indoor, both lights (5 scenes) & \textbf{0.713} & 0.678 & 0.704 & $-$0.009 [$-$0.038, 0.023] \\
\quad same light & \textbf{0.727} & 0.687 & 0.706 & $-$0.022 [$-$0.054, 0.005] \\
\quad different light & 0.701 & 0.670 & \textbf{0.703} & +0.003 [$-$0.027, 0.043] \\
PASLCD outdoor (5 scenes, no claim) & \textbf{0.788} & 0.785 & 0.778 & $-$0.009 [$-$0.041, 0.036] \\
\bottomrule
\end{tabular}
\end{table}

\begin{figure}[!htbp]
\centering
\includegraphics[width=\linewidth]{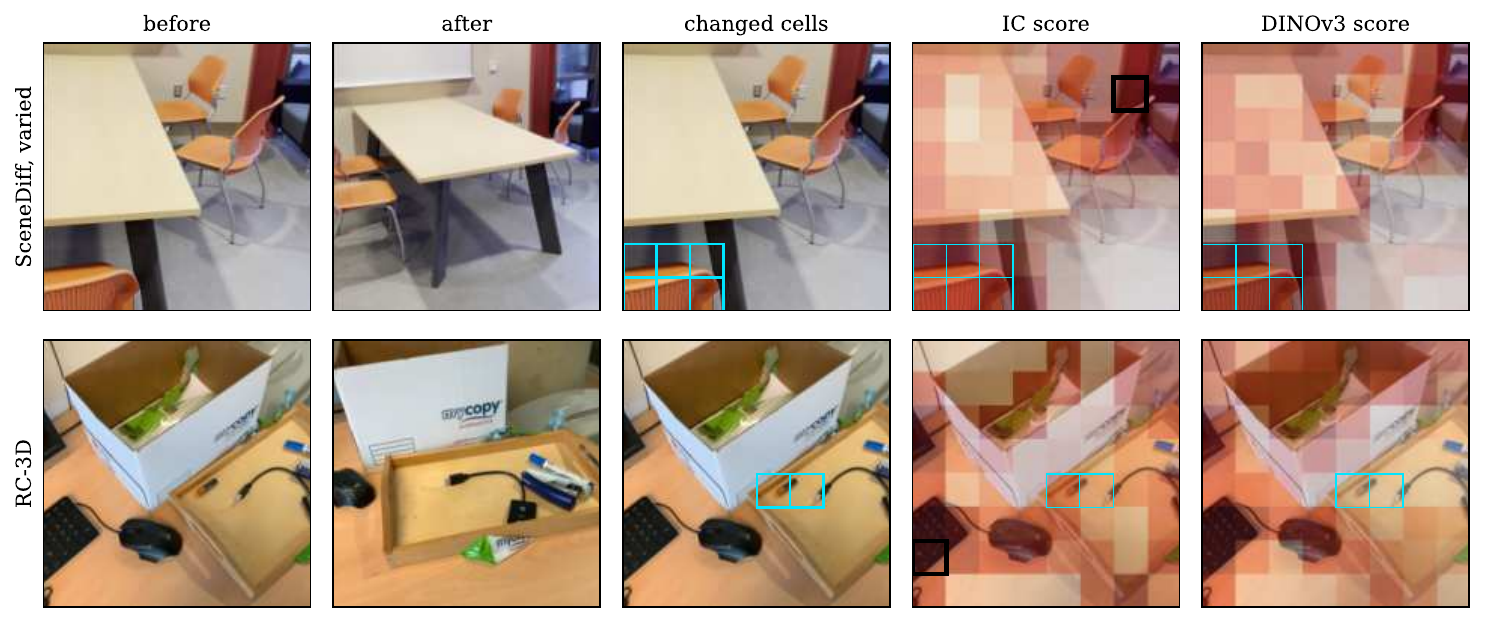}
\caption{\textbf{Where IC misses.} One varied SceneDiff pair and one RC-3D pair in which IC's highest-scoring cell is not a changed cell. The rule was fixed before any pair was viewed: among the misses, take the pair with the median IC within-pair AUC. Cyan: changed cells; black: IC's top cell; darker red: higher score, ranked within the frame. In both pairs IC fires on content the other view does not show (a curtain, a keyboard corner), because the score is one minus the best match in the other view. Such misses are common to both models: IC misses in 98 of 140 varied pairs with a change and 61 of 100 RC-3D pairs, DINOv3 in 92 and 59. Within-pair AUC, IC vs.\ DINOv3: 0.68 vs.\ 0.74 (top) and 0.61 vs.\ 0.10 (bottom).}
\label{fig:misses}
\end{figure}

\section{Analysis plans and provenance}
\label{app:prereg}

Every decision rule was written and hashed before the corresponding data were generated or scored: passive-learner control and its brightness-normalised addendum; real-data plan with four dated addenda (DROID recipe fixed on a 100-episode inspection sample that is never scored); kitchen break tests; real-nuisance split; IC-only control and its real-data addendum; DROID $2{\times}2$; loss-weight sweep; random-A and balanced revisit tests; action-free-predictor and no-lamp controls; supervised change head; memory question answering; closed-loop patrol; SceneDiff device split; first-view checks, encoder size and change-kind split on the balanced test. Deviations are stated where they occur. One deviation occurred in the balanced revisit test. Its first scoring run stopped on a larger-encoder checkpoint matched by the default file pattern. We reran it with the paper's models listed explicitly; the readout and pairs are unchanged. A second deviation: SceneDiff and DROID intervals use 1,000 resamples of pairs, where the plan specified 2,000; a SceneDiff pair is one scene, so the unit is the one planned. The plan files and their MD5 hashes are released with the code.

\newpage
\section*{ICWM Paper Checklist}

\begin{enumerate}

\item {\bf Claims}
    \item[] Question: Do the main claims made in the abstract and introduction accurately reflect the paper's contributions and scope?
    \item[] Answer: \answerYes{} 
    \item[] Justification: The abstract and introduction state the simulation results, the transfer results and the real-data results, and the introduction's findings name the conditions under which each holds; Sections 7 and 8 report where IC does not beat DINOv3, and Section 9 states the remaining limitations.

\item {\bf Limitations}
    \item[] Question: Does the paper discuss the limitations of the work performed by the authors?
    \item[] Answer: \answerYes{} 
    \item[] Justification: Sections 7 and 8 state where each real-image result holds and where it does not (varied scenes, real rescans, agency on real video, the post-hoc backbone setting); Section 9 adds the remaining limits (learned predictor tested in simulation, one encoder family, re-inspection policy, privacy).

\item {\bf Theory assumptions and proofs}
    \item[] Question: For each theoretical result, does the paper provide the full set of assumptions and a complete (and correct) proof?
    \item[] Answer: \answerYes{} 
    \item[] Justification: Proposition~\ref{prop:main} is stated in Section~\ref{sec:problem} with its assumptions (rank $r$ of the agent's own changes, coverage $c$ of the nuisance pairs); the full proof is in Appendix~\ref{app:theory}, and Appendix~\ref{app:sweep} tests each part in simulation.

    \item {\bf Experimental result reproducibility}
    \item[] Question: Does the paper fully disclose all the information needed to reproduce the main experimental results of the paper to the extent that it affects the main claims and/or conclusions of the paper (regardless of whether the code and data are provided or not)?
    \item[] Answer: \answerYes{} 
    \item[] Justification: Sections 4--5 and Appendix B give architecture, losses, thresholds, data generation, schedule and evaluation scores.
    \item[] Guidelines:
    \begin{itemize}
        \item The answer NA means that the paper does not include experiments.
        \item If the paper includes experiments, a No answer to this question will not be perceived well by the reviewers: Making the paper reproducible is important, regardless of whether the code and data are provided or not.
        \item If the contribution is a dataset and/or model, the authors should describe the steps taken to make their results reproducible or verifiable. 
        \item Depending on the contribution, reproducibility can be accomplished in various ways. For example, if the contribution is a novel architecture, describing the architecture fully might suffice, or if the contribution is a specific model and empirical evaluation, it may be necessary to either make it possible for others to replicate the model with the same dataset, or provide access to the model. In general. releasing code and data is often one good way to accomplish this, but reproducibility can also be provided via detailed instructions for how to replicate the results, access to a hosted model (e.g., in the case of a large language model), releasing of a model checkpoint, or other means that are appropriate to the research performed.
        \item While ICWM does not require releasing code, the conference does require all submissions to provide some reasonable avenue for reproducibility, which may depend on the nature of the contribution. For example
        \begin{enumerate}
            \item If the contribution is primarily a new algorithm, the paper should make it clear how to reproduce that algorithm.
            \item If the contribution is primarily a new model architecture, the paper should describe the architecture clearly and fully.
            \item If the contribution is a new model (e.g., a large language model), then there should either be a way to access this model for reproducing the results or a way to reproduce the model (e.g., with an open-source dataset or instructions for how to construct the dataset).
            \item We recognize that reproducibility may be tricky in some cases, in which case authors are welcome to describe the particular way they provide for reproducibility. In the case of closed-source models, it may be that access to the model is limited in some way (e.g., to registered users), but it should be possible for other researchers to have some path to reproducing or verifying the results.
        \end{enumerate}
    \end{itemize}

\item {\bf Open access to data and code}
    \item[] Question: Does the paper provide open access to the data and code, with sufficient instructions to faithfully reproduce the main experimental results, as described in supplemental material?
    \item[] Answer: \answerNo{} 
    \item[] Justification: Code and generated data will be released with the camera-ready version; external datasets are public under their own licences.
    \item[] Guidelines:
    \begin{itemize}
        \item The answer NA means that paper does not include experiments requiring code.
        \item Please see the ICWM code and data submission guidelines (as published by the ICWM organizers) for more details.
        \item While we encourage the release of code and data, we understand that this might not be possible, so “No” is an acceptable answer. Papers cannot be rejected simply for not including code, unless this is central to the contribution (e.g., for a new open-source benchmark).
        \item The instructions should contain the exact command and environment needed to run to reproduce the results. See the ICWM code and data submission guidelines for more details.
        \item The authors should provide instructions on data access and preparation, including how to access the raw data, preprocessed data, intermediate data, and generated data, etc.
        \item The authors should provide scripts to reproduce all experimental results for the new proposed method and baselines. If only a subset of experiments are reproducible, they should state which ones are omitted from the script and why.
        \item At submission time, to preserve anonymity, the authors should release anonymized versions (if applicable).
        \item Providing as much information as possible in supplemental material (appended to the paper) is recommended, but including URLs to data and code is permitted.
    \end{itemize}

\item {\bf Experimental setting/details}
    \item[] Question: Does the paper specify all the training and test details (e.g., data splits, hyperparameters, how they were chosen, type of optimizer, etc.) necessary to understand the results?
    \item[] Answer: \answerYes{} 
    \item[] Justification: Section 5 and Appendix B give the training and evaluation details, including how every threshold was fixed.

\item {\bf Experiment statistical significance}
    \item[] Question: Does the paper report error bars suitably and correctly defined or other appropriate information about the statistical significance of the experiments?
    \item[] Answer: \answerYes{} 
    \item[] Justification: Three seeds per condition; 95\% bootstrap intervals over houses (or sequences, pairs) with seeds averaged inside each resample; per-seed values in Appendix B.

\item {\bf Experiments compute resources}
    \item[] Question: For each experiment, does the paper provide sufficient information on the computer resources (type of compute workers, memory, time of execution) needed to reproduce the experiments?
    \item[] Answer: \answerYes{} 
    \item[] Justification: Section 5: one NVIDIA H200 per run; about 20 minutes per ViT-S run, 1.5 hours per ViT-B run and 5 hours per ViT-L run; about 190 GPU hours for all 197 logged training runs, pilots included. Data generation uses CPU rendering workers.
    
\item {\bf Code of ethics}
    \item[] Question: Does the research conducted in the paper conform, in every respect, with the ICWM Code of Ethics (as published by the ICWM organizers)?
    \item[] Answer: \answerYes{} 
    \item[] Justification: The work uses simulators and public datasets and conforms to the code of ethics.
    \item[] Guidelines:
    \begin{itemize}
        \item The answer NA means that the authors have not reviewed the ICWM Code of Ethics.
        \item If the authors answer No, they should explain the special circumstances that require a deviation from the Code of Ethics.
        \item The authors should make sure to preserve anonymity (e.g., if there is a special consideration due to laws or regulations in their jurisdiction).
    \end{itemize}

\item {\bf Broader impacts}
    \item[] Question: Does the paper discuss both potential positive societal impacts and negative societal impacts of the work performed?
    \item[] Answer: \answerYes{} 
    \item[] Justification: Change detection for household robots; misuse risk (surveillance of changes in private spaces) is noted in Section 9.
    
\item {\bf Safeguards}
    \item[] Question: Does the paper describe safeguards that have been put in place for responsible release of data or models that have a high risk for misuse (e.g., pretrained language models, image generators, or scraped datasets)?
    \item[] Answer: \answerNA{} 
    \item[] Justification: No high-risk models or scraped datasets are released.

\item {\bf Licenses for existing assets}
    \item[] Question: Are the creators or original owners of assets (e.g., code, data, models), used in the paper, properly credited and are the license and terms of use explicitly mentioned and properly respected?
    \item[] Answer: \answerYes{} 
    \item[] Justification: AI2-THOR/ProcTHOR, PyBullet, ChangeSim, 3RScan (terms of use accepted), SceneDiff (MIT), DROID (CC BY 4.0), HD-EPIC, DINOv3, V-JEPA 2, Depth Anything V2, CYWS-3D are cited with their licences.

\item {\bf New assets}
    \item[] Question: Are new assets introduced in the paper well documented and is the documentation provided alongside the assets?
    \item[] Answer: \answerNA{} 
    \item[] Justification: No new assets are released with the submission.

\item {\bf Crowdsourcing and research with human subjects}
    \item[] Question: For crowdsourcing experiments and research with human subjects, does the paper include the full text of instructions given to participants and screenshots, if applicable, as well as details about compensation (if any)? 
    \item[] Answer: \answerNA{} 
    \item[] Justification: No crowdsourcing or human subjects.
    \item[] Guidelines:
    \begin{itemize}
        \item The answer NA means that the paper does not involve crowdsourcing nor research with human subjects.
        \item Including this information in the supplemental material is fine, but if the main contribution of the paper involves human subjects, then as much detail as possible should be included in the main paper. 
        \item According to the ICWM Code of Ethics, workers involved in data collection, curation, or other labor should be paid at least the minimum wage in the country of the data collector. 
    \end{itemize}

\item {\bf Institutional review board (IRB) approvals or equivalent for research with human subjects}
    \item[] Question: Does the paper describe potential risks incurred by study participants, whether such risks were disclosed to the subjects, and whether Institutional Review Board (IRB) approvals (or an equivalent approval/review based on the requirements of your country or institution) were obtained?
    \item[] Answer: \answerNA{} 
    \item[] Justification: No human subjects.
    \item[] Guidelines:
    \begin{itemize}
        \item The answer NA means that the paper does not involve crowdsourcing nor research with human subjects.
        \item Depending on the country in which research is conducted, IRB approval (or equivalent) may be required for any human subjects research. If you obtained IRB approval, you should clearly state this in the paper. 
        \item We recognize that the procedures for this may vary significantly between institutions and locations, and we expect authors to adhere to the ICWM Code of Ethics and the guidelines for their institution. 
        \item For initial submissions, do not include any information that would break anonymity (if applicable), such as the institution conducting the review.
    \end{itemize}

\item {\bf Declaration of LLM usage}
    \item[] Question: Does the paper describe the usage of LLMs if it is an important, original, or non-standard component of the core methods in this research? Note that if the LLM is used only for writing, editing, or formatting purposes and does not impact the core methodology, scientific rigorousness, or originality of the research, declaration is not required.
    \item[] Answer: \answerYes{} 
    \item[] Justification: LLM assistants were used for code, analysis scripts and editing; all numbers were checked against result files.
    \item[] Guidelines:
    \begin{itemize}
        \item The answer NA means that the core method development in this research does not involve LLMs as any important, original, or non-standard components.
        \item Please refer to the ICWM LLM policy (as published by the ICWM organizers) for what should or should not be described.
    \end{itemize}

\end{enumerate}

\end{document}